\documentclass[10pt,twocolumn,letterpaper]{article}

\usepackage[pagenumbers]{cvpr} 

\usepackage{cuted} 

\usepackage{currfile} 

\usepackage{caption} 

\usepackage{microtype}
\usepackage{comment}
\usepackage{multirow}
\usepackage{etoc}
\newcommand{\ourmethod}{TerraZoom-RAE}

\newcommand{\metrictablebest}[1]{\colorbox{red!25}{#1}}
\newcommand{\metrictablesecond}[1]{\colorbox{orange!25}{#1}}
\newcommand{\metrictablethird}[1]{\colorbox{yellow!25}{#1}}

\definecolor{cvprblue}{rgb}{0.21,0.49,0.74}
\usepackage[pagebackref,breaklinks,colorlinks,allcolors=cvprblue]{hyperref}

\def\confName{CVPR}
\def\confYear{2027}

\title{\ourmethod: Arbitrary-Scale Super-Resolution of Sentinel-2 Imagery \\ with Representation Autoencoders}

\author{%
  Pranav Asthana$^{1,2}$
  \hspace{2em}
  Elizabeth Mary Hou$^{2}$
  \hspace{2em}
  Matthias Zwicker$^{1}$
  \\
    [0.4em]
    $^{1}$University of Maryland, College Park \qquad $^{2}$Systems and Techonology Research (STR)\\
    [0.4em]
   \url{https://terrazoom-rae.github.io}
}
\begin{document}

\twocolumn[{%
    \renewcommand\twocolumn[1][]{#1}%
    \maketitle
    \vspace{-6mm}
    \includegraphics[width=\linewidth]{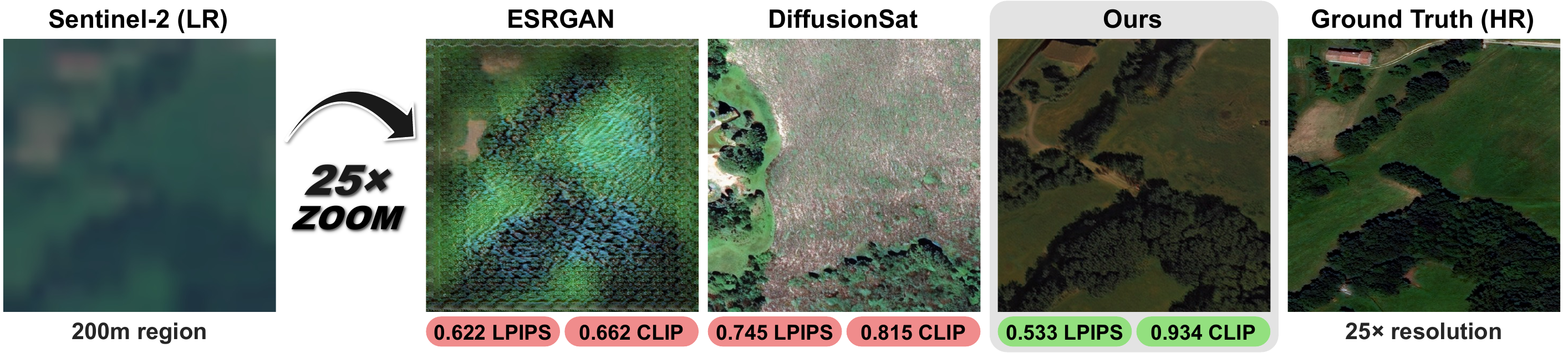}
    \vspace{-6mm}
    \captionsetup{type=figure}
    \caption{\textbf{Super-Resolution of Sentinel-2 satellite images.} 
    We super-resolve publicly available Sentinel-2 images to over $25\times$, generating in the representation space of DINOv2~\cite{oquab2024dinov2,zheng2026diffusion}. Our method yields high-fidelity images with improved semantic and perceptual quality compared to prior generative methods such as DiffusionSat~\cite{khanna2024diffusionsat} and ESRGAN~\cite{wang2019esrgan}.
    }
    \label{fig:teaser}
    \vspace{3mm}
}]

\begin{abstract}
High-resolution remote-sensing imagery is essential for large-scale Earth monitoring, yet it remains scarce and costly to acquire. A natural alternative is to super-resolve widely available low-resolution imagery; however, existing methods typically operate at small, fixed upsampling ratios. Consequently, they offer limited scale flexibility and do not yield sharp images that align with human preferences. We present \ourmethod, a generative framework for high-fidelity super-resolution (SR) of Sentinel-2 imagery with continuous scale control. Given a low-resolution Sentinel-2 RGB image, our method generates high-resolution imagery at smoothly variable SR factors up to 29.5$\times$. Our approach trains a flow-matching model in the representation space of DINOv2, leveraging its strong pre-trained visual prior for large-factor image SR. We condition our model on physical ground scale and train with augmented data for continuous scale control.
We evaluate on functional map of the world (fMoW-Sentinel), WorldStrat and
GeoSR-Bench; at large and moderate factor SR, we outperform prior approaches on perceptual, semantic and distributional quality metrics, with FID 10.7 on 25--29.5$\times$ SR, compared to 35.4 for the next best method.
\end{abstract}    
\section{Introduction}
\label{sec:intro}

Satellite-based Earth monitoring is essential for applications such as urban planning, disaster response,  and agricultural assessment, all of which require frequent captures of large geographic regions.
Sentinel-2, a European Space Agency (ESA) program, provides such imagery publicly and at scale, with at most a 5-day revisit rate. However, Sentinel-2 images are low-resolution, with a ground sampling distance (GSD) of $10$\,m/px -- each pixel spans a $10$\,m$\times10$\,m ground region -- a scale at which individual buildings, trees, and narrow roads are not discernible. High-resolution satellite and aerial imagery at $0.3$--$1$\,m GSD captures these structures, but its acquisition and adoption for large-scale
monitoring remain challenging due to costly commercial satellites and low revisit rates. To address this gap, we propose to super-resolve Sentinel-2 imagery to under $0.4$\,m GSD, a super-resolution (SR) factor beyond $25\times$ which is far larger than the $4\times$ that most Sentinel-2 SR models target~\cite{donike2025trustworthy,sarmad2025difffusr}, where the structures of interest remain unresolved.
At such high SR factors, the problem is severely under-determined:  many high-resolution (HR) images are consistent with the low-resolution (LR) observation.
Methods trained with pixel-space reconstruction losses~\cite{zhang2024transcending,chen2024recursive} converge to the mean in pixel space, resulting in oversmoothed images that lack the fine structure we aim to recover.
Generative models instead learn a prior over the distribution of HR images and return sharp solutions sampled from it. The facade of a building, for example, may be indistinguishable in LR, while the surrounding context still identifies the structure as a building; the prior supplies texture consistent with that interpretation.
Two questions therefore govern large-factor Sentinel-2 SR: \emph{what} detail to add, and \emph{how much}. 

The choice of generation space determines what detail a model can synthesize. Latent diffusion models operate in the latent space of a VAE~\cite{rombach2022high}, which is trained
for reconstruction and is therefore organized around pixel-level appearance.
Representation autoencoders (RAEs)~\cite{zheng2026diffusion} replace the VAE with a
pretrained visual encoder such as DINOv2~\cite{oquab2024dinov2}, paired with a trained decoder.
The DINOv2 latent space is semantically
organized~\cite{shi2026latent} and RAE shows that generating in
this space improves both training efficiency and sample quality.
For our high-factor SR task, where fine-detail must be synthesized from a coarse scene layout, 
such a semantic prior can help guide generation. 
While DINOv2 is trained on natural images, we find that the semantic prior transfers, requiring only light decoder adaptation to the target sensor (\Cref{sec:decoder}).

How much detail a model adds is determined by its training pairs: one LR--HR sensor pairing yields a fixed SR factor, tied to the training set.
For continuous level of detail synthesis, we must also specify source and target resolution. 
A scale factor specifies this poorly for overhead imagery: $10$\,m to $2.5$\,m and
$2$\,m to $0.5$\,m are both $4\times$ SR, yet represent different levels of detail.
We instead condition our model on source and target GSD, and augment our training set with
synthetic pairs spanning a continuous range of source and target GSDs (\Cref{sec:scale_augmentation}). A single model then generates across a range of target GSD values (\Cref{fig:gsd_qualitative}).

Our resulting method, \ourmethod, combines a conditional flow matching model~\cite{lipman2023flowmatching, liu2023flowstraight} in the DINOv2~\cite{oquab2024dinov2} latent space with GSD conditioning for arbitrary-scale super-resolution of Sentinel-2 imagery.
The LR and HR images are both resized to a common spatial grid and encoded using the frozen DINOv2 encoder. A flow model then learns to generate HR features, conditioned on LR features and the source and target GSDs, which are finally decoded to RGB using a fine-tuned decoder. 
The same trained flow model can be integrated in multiple ODE steps to yield sharp samples, or in a single step to yield the conditional mean, trading perceptual quality for pixel fidelity.
In summary, we propose the following contributions:

\begin{enumerate}
    \item A generative framework for large-factor Sentinel-2 super-resolution
    that performs conditional flow matching in a frozen DINOv2 representation
    space, yielding over $25\times$ SR. We show that a representation learned from natural
images transfers to overhead imagery, with only the RGB decoder adapted to the
target sensor.

    \item GSD conditioning with scale-augmented training, which lets a single
    model generate imagery at any target GSD beyond the range covered by paired cross-sensor data.

    \item State-of-the-art perceptual, semantic and distributional quality at medium and large
    factor SR ($16$--$29\times$) across cross-sensor benchmarks fMoW-Sentinel~\cite{christie2018functional,cong2022satmae} and GeoSR-Bench~\cite{li2026beyond}. 

\end{enumerate}
\begin{figure*}[htbp!]
    \centering
    \includegraphics[width=\linewidth]{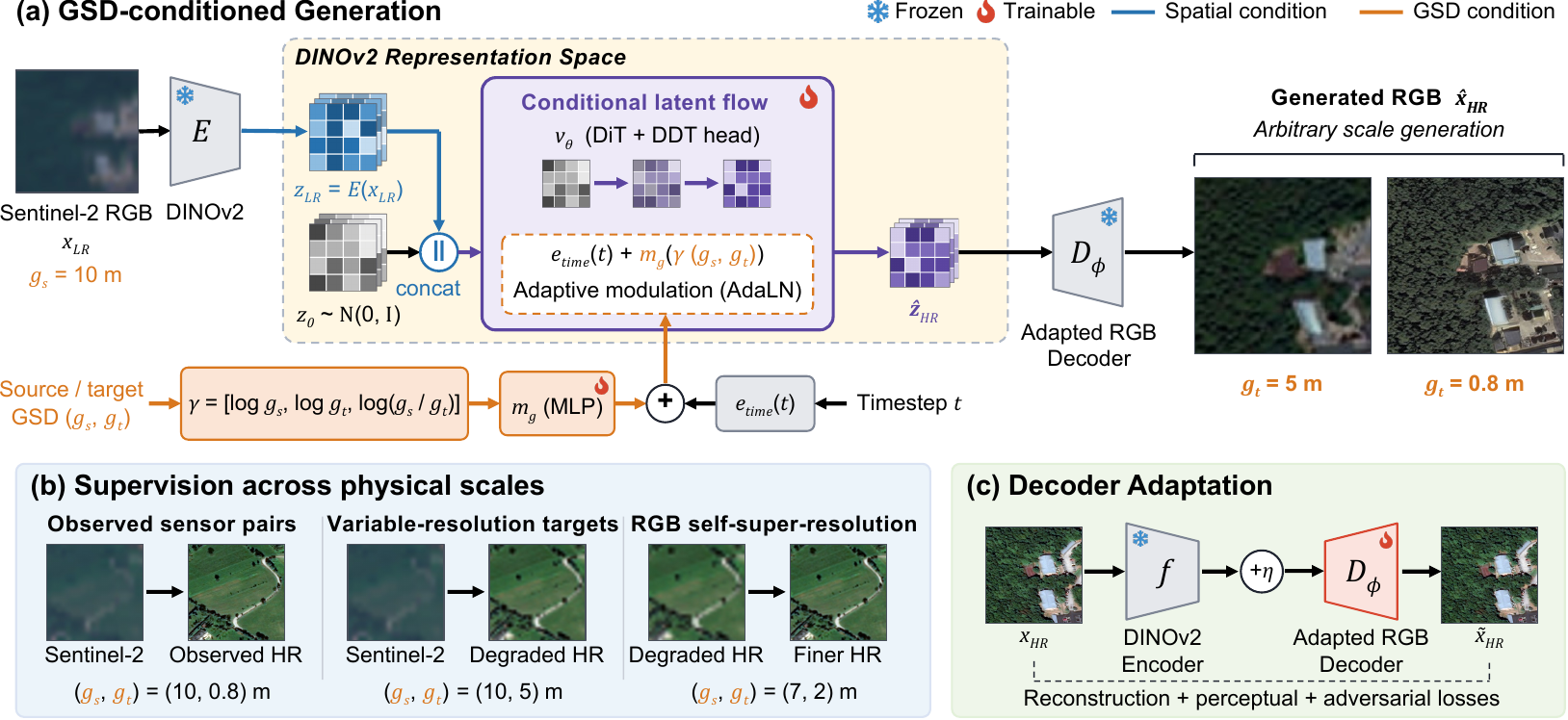}
    \caption{\textbf{Overview of our framework.} (a) We train a conditional flow model in the DINOv2~\cite{oquab2024dinov2} representation space to predict a high-resolution (HR) RGB image $\widehat x_{HR}$ given a low-resolution (LR) Sentinel-2 image $x_{LR}$. The flow model is a DiT with DDT head, 
    conditioned on the DINOv2 embedding of $x_{LR}$ along with Gaussian noise.
    It is further conditioned on the source and target ground sampling distances (GSDs) $g_s$ and $g_t$ through adaptive modulation (AdaLN), specifying how much detail to generate. (b) We augment our cross-sensor training with synthetic pairs to supervise across a continuous range of source and target GSDs. (c) The decoder $D_\phi$ is adapted from the RAE decoder to match the appearance of the target sensor.}
    \label{fig:pipeline_figure}
\end{figure*}

\section{Related Work}
\label{sec:related}

\paragraph{Generative super-resolution.}
Super-resolution (SR) is an ill-posed problem: many high-resolution (HR) images are
consistent with a single low-resolution (LR) observation. SR methods trained
with pixel-wise reconstruction losses, such as transformers~\cite{liang2021swinir,zhang2024transcending,chen2024recursive,ray2024cfat,wang2024camixersr},
tend to produce over-smoothed images that lack fine
texture~\cite{wang2019esrgan,blau2018perception}. GAN-based
methods~\cite{wang2019esrgan,wang2021realesrgan,li2024sed} add an adversarial
loss that encourages outputs to match the distribution of real images, which
yields sharper and more realistic textures, but their training can be
unstable~\cite{saharia2023image}. Diffusion
models~\cite{saharia2023image,chen2024binarized,zhang2025uncertainty,wang2024exploiting}, instead,
learn this distribution by iteratively denoising a noisy sample conditioned
on the LR input, so that each noise draw yields a different plausible HR
image. StableSR~\cite{wang2024exploiting} adapts a pretrained text-to-image
diffusion model to real-world SR, and more recent methods additionally condition
on text prompts extracted from the LR image to provide semantic
guidance~\cite{wu2024seesr,yu2024scaling}.
While these methods are evaluated at moderate fixed SR factors ($4$--$8\times$) on natural images, we target cross-sensor satellite SR with continuous scale factors over $25\times$.

\vspace{-3mm}

\paragraph{Generation in representation spaces.}
Latent diffusion models typically generate in the latent space of a
VAE~\cite{rombach2022high}. REPA~\cite{yu2025representation} showed that
aligning diffusion features with a pretrained self-supervised encoder
improves training efficiency and generation quality.
RAE~\cite{zheng2026diffusion} instead replaces the VAE with a frozen DINOv2~\cite{oquab2024dinov2} encoder and a trained decoder.
Related works augment the frozen features with a learned
residual~\cite{shi2026latent} or fuse features from multiple encoder
layers~\cite{singh2026raev2} to further improve reconstruction and generation
quality. While these works address image generation, concurrent work RAESR~\cite{lei2026superresolution} trains a one-pass decoder on fused multi-layer features of a frozen representation encoder for $4\times$ real-world SR of natural images. 
In contrast, we train a conditional flow-matching model in the DINOv2 representation space for cross-sensor satellite SR at much larger factors (over $25\times$).

\vspace{-3mm}

\paragraph{Satellite image super-resolution.}
SR methods can be applied to Sentinel-2 imagery, but need to be
trained on cross-sensor pairs, where the HR target is acquired by a
different satellite or aerial sensor. GeoSR-Bench~\cite{li2026beyond}
evaluates such models on $16\times$ SR from Sentinel-2 to 0.6\,m NAIP~\cite{usda2023naip} HR aerial
imagery, but these models struggle to produce realistic texture. Diffusion-based models designed for
Sentinel-2, such as LDSR-S2~\cite{donike2025trustworthy} and
DiffFuSR~\cite{sarmad2025difffusr}, are trained for a fixed
factor of $4\times$, from 10\,m to 2.5\,m. At larger factors,
SGDM~\cite{wang2025semantic} reaches $32\times$ but relies on vector maps as
additional semantic guidance. DiffusionSat~\cite{khanna2024diffusionsat}, a generative foundation model for satellite imagery, super-resolves multispectral Sentinel-2 images to
high-resolution RGB, though we find it hallucinates content that often deviates from the ground truth. Our method addresses these limitations: it requires no auxiliary guidance, supports continuous scale factors to over $25\times$, and
improves perceptual and distributional quality over prior work.

\vspace{-3mm}

\paragraph{Arbitrary-scale super-resolution.}
Arbitrary-scale SR methods handle a continuous range of scale factors with
a single model, and differ in how that scale is specified. LIIF~\cite{chen2021learning}
and SRNO~\cite{wei2023super} specify it as the ratio between the LR and
HR pixel grids, using implicit functions and neural operators
respectively, and NeurOp-Diff~\cite{xu2025neuropdiff} conditions a
diffusion model on neural-operator features for continuous SR of remote
sensing images. 
For satellite imagery, however, a ratio does not determine the
level of detail in the output, which depends on the source and target
ground sampling distances (GSDs).
A second group of methods specifies scale physically using GSD.
DiffusionSat~\cite{khanna2024diffusionsat} conditions generation on
metadata that accompanies satellite imagery -- geolocation,
acquisition date, cloud cover and GSD -- which specifies the output level of detail.
Concurrent work MultiAltitudeSR~\cite{jiang2026multialtitudesr}
conditions UAV image SR on source and target GSDs, but supports only a
discrete set of GSDs, at scale factors up to $6\times$. 
However, both receive SR supervision
only at the GSD combinations their training pairs provide.
In contrast, we condition on source
and target GSDs and train with scale augmentation, supplying supervision
across a continuous range of source and target resolutions at factors from just over $1\times$ to $29.5\times$.

\section{Method}
\label{sec:method}
In~\Cref{fig:pipeline_figure}, we provide an overview of \ourmethod, a conditional flow model for arbitrary-scale super-resolution of overhead imagery. 
Our framework combines spatial features from low-resolution observations with source and target ground sampling distances (GSDs), conditioning generation on both scene content and the target physical resolution.
In this section, we define the source and target representations (\Cref{sec:method_formulation}), present our GSD-conditioned flow matching model and scale-augmented supervision (\Cref{sec:flow}), and describe how we adapt the representation decoder to match the target image distribution (\Cref{sec:decoder}).


\subsection{Representation-Space Formulation}
\label{sec:method_formulation}
We formulate cross-sensor super-resolution as a conditional generation problem in the DINOv2 feature space. 
Following representation autoencoders (RAE)~\cite{zheng2026diffusion}, we pair a frozen DINOv2 encoder~\cite{oquab2024dinov2} $f$, with an RGB decoder $D_\phi$ adapted to the target imagery (\Cref{sec:decoder}). The decoder maps encoder features back to RGB images $\widetilde x=D_\phi(f(x))$.
Let $\mu$ and $\sigma^2$ denote the mean and variance of the pretrained encoder latents across the entire training set. We define the normalized encoder as
\begin{equation}
  E(x)=\frac{f(x)-\mu}{\sqrt{\sigma^2+\varepsilon}},
  \label{eq:sr_normalization}
\end{equation}
where $\varepsilon$ ensures numerical stability. 
We construct training pairs in physical coordinates: a sampled ground region determines a crop in each sensor through its native GSD. Both crops are resized to a common canvas ($256$\,px, $512$\,px or $1024$\,px) bi-cubically before encoding, giving source and target features on the same spatial grid and covering the same physical extent. We track effective GSD after resampling; enlarging a crop onto a denser canvas does not improve sensor resolution, while downsampling reduces effective resolution. This alignment allows source and target features to be concatenated at corresponding spatial locations throughout the generative process.
For source $x_{LR}$ and target $x_{HR}$ RGB images resized to a common canvas, we compute
\begin{equation}
\begin{aligned}
 z_{LR}=E(x_{LR}),\quad & z_{HR}=E(x_{HR}),\\
 z_{LR},z_{HR}&\in\mathbb{R}^{C\times h\times w}.
 \label{eq:sr_features}
\end{aligned}
\end{equation}
Here $z_{LR}$ is the low-resolution condition and $z_{HR}$ is the high-resolution
target, with $C$ feature channels on an $h\times w$ spatial grid. 



\subsection{GSD-Conditioned Flow for Super-Resolution}
\label{sec:flow}
We model the generative process as a conditional latent flow matching problem.
Flow matching~\cite{lipman2023flowmatching} learns a time-dependent velocity field
that transports a reference to a data distribution. We use the
linear path of rectified flow~\cite{liu2023flowstraight} to learn a flow or velocity field $v_{\theta}$ from Gaussian noise to the high resolution target distribution in feature space.
\vspace{-3mm}
\paragraph{Flow matching objective.}
Given a target latent $z_{HR}$, independent Gaussian noise $z_0\hspace{-0.4mm}\sim\mathcal{N}(0,I)$, and low-resolution condition $z_{LR}$, at each training step we sample a timestep $t$ from a logit-normal distribution, shifted by the effective latent dimension to account for high-resolution generation~\cite{zheng2026diffusion,esser2024scaling}. We evaluate the flow matching loss $\mathcal{L}_{\mathrm{FM}}$ as:
\begin{equation}
  \begin{aligned}
    z_t &= (1-t)z_0+t z_{HR}, \\
    \mathcal{L}_{\mathrm{FM}}
      &= \mathbb{E}\!\left[\frac{1}{d}\left\|
          v_\theta(z_t,t,z_{LR},\gamma)-(z_{HR}-z_0)
        \right\|_2^2\right],
  \end{aligned}
  \label{eq:fm-loss}
\end{equation}
%
%
where $\gamma$ is a GSD condition vector (Equation \ref{eq:gsd_vector}), and $d=C\times h \times w$ is the latent dimension.
We parameterize the flow field $v_\theta$ using RAE's Diffusion Transformer (DiT) with a DDT head~\cite{peebles2023scalable,zheng2026diffusion,wang2026ddt}. The aligned source features and current state are concatenated as $[z_{LR},z_t]$ and embedded as spatial tokens.
A transformer backbone supplies contextual features to a shallow, wider prediction head, outputting feature-space velocities. 


\vspace{-3mm}
\paragraph{Physical-scale conditioning.}
\label{sec:gsd_conditioning}
A model trained with paired LR--HR images at a fixed canvas size receives no input on how much detail to add; its only cue is how blurry the LR crop appears once resized onto the common canvas. With a fixed source GSD and canvas size, that cue is determined entirely by the ground extent of the crop: a $200$\,m region covers $20$\,px in Sentinel-2 and appears far blurrier on a $512$\,px canvas than a $1000$\,m region at $100$\,px. Relying on blur alone therefore ties the output resolution to the region size, since a $200$\,m region is always rendered at $200$\,m$/512$\,px $\approx 0.39$\,m$/$px. To perform continuous scale super-resolution, we must inform the model of the target GSD, and hence how much detail to add.

Let $g_s$ and $g_t$ denote effective source and target GSDs in meters per pixel.
We represent absolute resolution and relative magnification explicitly with
\begin{equation}
  \gamma(g_s,g_t)=
    \left[\log g_s,\;\log g_t,\;\log(g_s/g_t)\right].
  \label{eq:gsd_vector}
\end{equation}
We explicitly encode both source and target GSDs along with the scale ratio, allowing a single network to perform continuous scale SR 
down to the finest GSD the canvas supports ($200$m$/512$px $\approx 0.39$\,m$/$px for a $200$\,m  region at $512$\,px)
To condition our model with GSD information, we extend the timestep conditioning of the base DiT-DDT architecture, which uses AdaLN-style modulation and residual gating~\cite{peebles2023scalable,zheng2026diffusion}. A learned two-layer MLP maps the GSD descriptor to the backbone dimension $D$, and its output is added to the existing timestep embedding before the conditioning activation:
\begin{equation}
  \begin{aligned}
    m_g\left(\gamma(g_s,g_t)\right)&=\text{MLP}\left(\gamma(g_s,g_t)\right),\\
    q=\operatorname{SiLU}[e_{\mathrm{time}}&(t)+m_g\left(\gamma(g_s,g_t)\right)].
  \end{aligned}
  \label{eq:gsd_embedding}
\end{equation}
Here $e_{\mathrm{time}}$ is the Fourier time embedding, $m_g:\mathbb{R}^3\rightarrow\mathbb{R}^{D}$ is the learned GSD embedding mapping to the transformer width, and $\operatorname{SiLU}$ is the sigmoid linear unit~\cite{elfwing2018sigmoid}.
The existing modulation layers use the joint condition $q$ to predict
channel-wise shifts, scales, and residual gates for the attention and
feed-forward branches. We retain the base model's RMSNorm-based adaptive
modulation~\cite{zhang2019root}. GSD information also reaches the wider DDT head
through the spatial conditioning supplied by the backbone, following the base
architecture.

\vspace{-3mm}
\paragraph{Scale-augmented training.}
\label{sec:scale_augmentation}

GSD conditioning provides a mechanism for the model to interpolate to different GSD ranges seen during training. However, with paired Sentinel to HR images only, the model never sees GSD pairs outside a small band. To overcome this, we train our model with an augmented dataset comprising three complementary training-pair variants:

\begin{enumerate}
\item \textit{Observed sensor pairs.} Retain the Sentinel-2 observation and its
paired high-resolution RGB target, providing cross-sensor supervision.
\item \textit{Variable-resolution targets.} Retain the observed source while degrading its RGB target to an intermediate GSD, varying the resolution for the same scene evidence.
\item \textit{RGB self-super-resolution.} Construct both a degraded source and a finer target from high-resolution RGB imagery, varying the source resolution as well as the scale ratio, with $g_t<g_s$.
\end{enumerate}

The three branches receive equal weight. We sample degradation GSDs uniformly in log space within the available resolution bounds, reduce each image to the corresponding intermediate grid, and render it back on the common canvas. Labels use the realized source and target GSDs after resampling. The fixed
canvas exposes the flow to changes in effective image resolution without
changing token geometry or the implied GSD from blur cues. Together, these samples supply supervision for continuous and arbitrary target-GSD conditioning.

\vspace{-3mm}
\paragraph{Inference.}
\label{sec:sr_sampling}
At inference, we encode the low-resolution image $z_{LR}=E(x_{LR})$, specify the source and target GSD vector $\gamma(g_s,g_t)$, and
sample $z_0\sim\mathcal{N}(0,I)$. We solve the ODE using our learned model by integrating
\begin{equation}
  \frac{\mathrm{d}z_t}{\mathrm{d}t}=v_\theta(z_t,t,z_{LR},\gamma),
  \qquad t:0\rightarrow1
  \label{eq:sr_ode}
\end{equation}
over 50 Euler steps.
The generated endpoint $\widehat z_{HR} = \widehat z_1$ is un-normalized to the original latent space and decoded as 
\begin{equation}
\widehat x_{HR}=D_\phi(\widehat z_{HR}\sqrt{\sigma^2+\varepsilon}+\mu),
\end{equation}
where $D_\phi$ is the RAE decoder fine-tuned for the target high-resolution sensor (\Cref{sec:decoder}). Different initial noise samples yield alternative
conditional samples. Varying the target GSD $g_t$ queries the same trained field for different levels of spatial detail. We also show 1-step ODE sampling, which yields the conditional mean rather than a sharp sample. \Cref{tab:flow_sr_metrics} shows that this approach improves pixel-fidelity at the cost of perceptual metrics. Additional details on model training and inference can be found in Appendix~\ref{sec:appendix_training_details}.

\subsection{Decoder Adaptation to Target Imagery}
\label{sec:decoder}

The pretrained RAE~\cite{zheng2026diffusion} decoder is trained on natural RGB images, whose appearance statistics differ from those of overhead imagery. 
We therefore fine-tune a separate decoder for each target sensor or dataset.
Following RAE, we reconstruct images from perturbed raw encoder features, adding noise to the raw features to accommodate for small errors in generation. 
For an image $x_{HR}$ the decoder predicts $\widetilde x_{HR}$ as
\begin{equation}
  \begin{aligned}
    \widetilde x_{HR}&=D_\phi\!\left(f(x_{HR})+\eta\right), \qquad \text{where}\\
    \eta\sim\mathcal N&(0,\sigma_n^2I) ,\qquad \sigma_n\sim\mathcal U(0,\tau)\\
  \end{aligned}
  \label{eq:decoder_reconstruction}
\vspace{-3mm}
\end{equation}
Here $\tau$ controls the variance of the added noise $\eta$. This stage uses only high-resolution images for supervision, and we combine an L1 loss with LPIPS~\cite{zhang2018unreasonable} and adversarial
supervision~\cite{esser2021taming,zheng2026diffusion}:
\begin{equation}
  \begin{aligned}
  \mathcal{L}_{\mathrm{rec}}
    &=\mathbb{E}\Big[\tfrac{1}{HW}\|\widetilde x_{HR}-x_{HR}\|_1\\
    &\qquad\quad+\lambda_{\mathrm{perc}}\operatorname{LPIPS}(\widetilde x_{HR},x_{HR})\Big],\\
  \mathcal{L}_{\mathrm{adv}}
    &=-\mathbb{E}\!\left[Q_\psi(\widetilde x_{HR})\right],\\
  \mathcal{L}_{\mathrm{dec}}
    &=\mathcal{L}_{\mathrm{rec}}
      +\lambda_{\mathrm{adv}}w_{\mathrm{adapt}}\mathcal{L}_{\mathrm{adv}}.
\end{aligned}
  \label{eq:decoder_loss}
\end{equation}
$H,W$ are the image height and width, $w_{adapt}$ an adaptive weight and $Q_\psi$ is a discriminator trained with the objective:
\begin{equation}
  \mathcal{L}_{D}=\tfrac12\mathbb{E}\!\Big[
    \max \{ 0, 1-Q_\psi(x_{HR})\} + \max\{0, 1+Q_\psi(\widetilde x_{HR})\}
  \Big].
  \label{eq:decoder_discriminator}
  \vspace{-4mm}
\end{equation}

\begin{figure*}[htbp!]
    \centering
    \includegraphics[width=\linewidth]{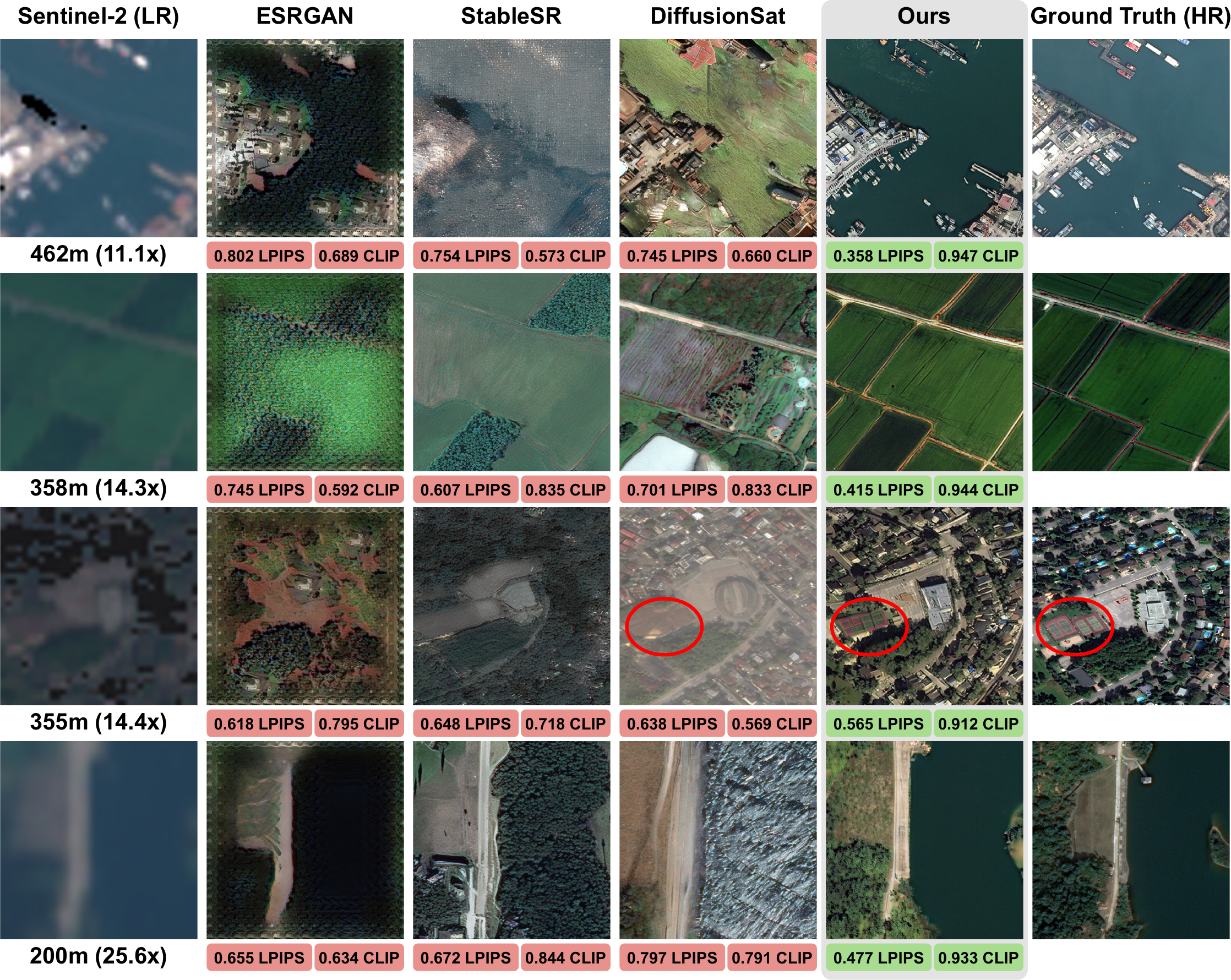}
    \vspace{-6mm}
    \caption{\textbf{Qualitative results on Sentinel-FMoW.} Our method produces sharp, perceptually realistic images while maintaining better fidelity with ground truth. ESRGAN~\cite{wang2019esrgan} fails at large factor SR with unrealistic artifacts, StableSR~\cite{wang2024exploiting} and DiffusionSat~\cite{khanna2024diffusionsat} generate plausible content but reconstruct semantically inaccurate structures (water body in rows 1 and 4), DiffusionSat~\cite{khanna2024diffusionsat} also reconstructs incorrect agricultural plot boundaries (row 2) and is unable to recover fine details (tennis courts in row 3). Additional results in Appendix~\ref{sec:additional_results}.}
    \label{fig:qualitative_comparison}
    \vspace{-4mm}
\end{figure*}

\section{Experiments}
\label{sec:experiments}

\paragraph{Datasets.}
We train and evaluate on three paired cross-sensor datasets that
together span a wide range of geographic regions, ground sampling distances (GSDs),
and super-resolution factors.
\textbf{fMoW-Sentinel}~\cite{christie2018functional,cong2022satmae} pairs
Sentinel-2 imagery at $10$\,m GSD with Functional Map of the World
imagery at $0.3$--$1.5$\,m GSD. We sample square region crops of requested size $200$--$1000$\,m and resize both source and target to $512$\,px. When an evaluation pair covers
less ground than the requested region size, we crop the largest region it
supports. 
Resizing a region of side $s$ to the $512$\,px canvas gives a canvas GSD of
$s/512$. Since upsampling adds no resolution, the effective target GSD is given by
$g_t = \max(s/512,\; g_\text{native})$. Over the evaluation set, $g_t$
ranges from $1.95$\,m/px to $0.34$\,m/px, giving SR
factors of $5.12\times$ to $29.5\times$ against the $10$\,m source.
The set contains $155{,}432$ training pairs
and $22{,}602$ held-out evaluation pairs. Beyond the high SR factor, matched pairs may vary in acquisition date,
and clouds may mask part of the Sentinel-2 input, making this the most
challenging dataset.
\textbf{WorldStrat}~\cite{cornebise2022open} pairs Sentinel-2 ($10$\,m)
with SPOT~6/7 imagery, resampled to $2.5$\,m GSD following baseline processing~\cite{sarmad2025difffusr}, giving a fixed $4\times$ factor. We use the official data splits: $3,102$ training pairs and $394$ test pairs.
\textbf{GeoSR-Bench}~\cite{li2026beyond} pairs Sentinel-2 with NAIP
imagery at $0.6$\,m GSD, a $16\times$ factor.
It comprises five datasets: Microsoft Building
Footprints~\cite{microsoft2018buildings}, Microsoft US
Roads~\cite{microsoft2020roads}, Vermont Land
Cover~\cite{uvm2024vermont}, Chesapeake Roads Spatial
Context~\cite{robinson2024seeing} and CHM-NAIP~\cite{allred2025canopy}. We adopt the benchmark splits
($1{,}600$ train / $160$ validation / $400$ test scenes) to finetune our model for each, and use $7,552$ of its separate pool of
$9,998$ super-resolution training scenes to adapt our model to NAIP imagery. We report downstream task performance in Appendix~\ref{sec:appendix_downstream}.

\begin{table*}[ht!]
\centering
\caption{\textbf{Image quality metrics across datasets.} The \metrictablebest{best}, \metrictablesecond{second best} and \metrictablethird{third best} results are highlighted in each group. The  ERGAS ratios used for the 4 groups are 25.6, 5.12, 4 and 16 from top to bottom.}
\vspace{-2mm}
\resizebox{\textwidth}{!}{
\begin{tabular}{c|l|cccccccc}
\toprule

\textbf{Dataset} & \textbf{Method} & PSNR~$\uparrow$ & ERGAS~$\downarrow$ & SSIM~$\uparrow$ & LPIPS~$\downarrow$ & CLIP~$\uparrow$ & DreamSim~$\downarrow$ & FID~$\downarrow$ & CMMD~$\downarrow$\\

\midrule

\multirow{6}{*}{\shortstack{
  \textbf{fMoW-Sentinel~\cite{cong2022satmae}}\\
  \textbf{25.6 -- 29.5 $\times$} \\
  \textbf{(up to 200\,m)}
}}
& Bicubic
& 6.9415 & 4.4266 & 0.0086 & 1.0126
& 0.5494 & 0.8682 & 717.0250 & 7.5992 \\
& ESRGAN~\cite{wang2019esrgan}
& \metrictablebest{12.0294} & \metrictablesecond{2.7832} & \metrictablesecond{0.1757} & \metrictablethird{0.6654}
& 0.7019 & 0.5911 & 170.3564 & 3.8604 \\
& StableSR~\cite{wang2024exploiting}
& \metrictablethird{11.8650} & \metrictablethird{3.0041} & \metrictablethird{0.1657} & \metrictablesecond{0.6488}
& \metrictablesecond{0.7828} & \metrictablesecond{0.4520} & \metrictablethird{40.8853} & \metrictablethird{0.7526} \\
& DiffusionSat~\cite{khanna2024diffusionsat}
& 10.6461 & 3.4513 & 0.1592 & 0.6701
& \metrictablethird{0.7582} & \metrictablethird{0.4638} & \metrictablesecond{35.4408} & \metrictablesecond{0.6269} \\
& Ours (1-step)
& \metrictablesecond{11.9781} & \metrictablebest{2.5925} & \metrictablebest{0.3175} & 0.9305
& 0.5652 & 0.7106 & 339.9868 & 5.6159 \\
& Ours
& 11.1057 & 3.1860 & 0.1639 & \metrictablebest{0.5875}
& \metrictablebest{0.8423} & \metrictablebest{0.3147} & \metrictablebest{10.7175} & \metrictablebest{0.1258} \\

\midrule

\multirow{6}{*}{\shortstack{
  \textbf{fMoW-Sentinel~\cite{cong2022satmae}}\\
  \textbf{5.12 -- 29.5$\times$} \\
  \textbf{(up to 1000\,m)}
}}
& Bicubic
& 7.1287 & 22.2646 & 0.0050 & 1.0123
& 0.5143 & 0.8809 & 707.9725 & 7.7194 \\
& ESRGAN~\cite{wang2019esrgan}
& 11.4414 & \metrictablethird{15.1059} & 0.1044 & \metrictablethird{0.6054}
& 0.7618 & 0.5396 & 148.8854 & 3.3273 \\
& StableSR~\cite{wang2024exploiting}
& \metrictablesecond{12.2518} & \metrictablesecond{14.4590} & \metrictablesecond{0.1377} & \metrictablesecond{0.5839}
& \metrictablesecond{0.8239} & \metrictablesecond{0.3460} & \metrictablethird{40.1343} & \metrictablethird{0.5000} \\
& DiffusionSat~\cite{khanna2024diffusionsat}
& 10.7022 & 17.1983 & 0.1198 & 0.6140
& \metrictablethird{0.8169} & \metrictablethird{0.3537} & \metrictablesecond{18.5558} & \metrictablesecond{0.4143} \\
& Ours (1-step)
& \metrictablebest{13.1068} & \metrictablebest{12.1513} & \metrictablebest{0.2479} & 0.8174
& 0.6613 & 0.4655 & 134.5105 & 1.1986 \\
& Ours
& \metrictablethird{11.6570} & 15.1559 & \metrictablethird{0.1370} & \metrictablebest{0.5215}
& \metrictablebest{0.8806} & \metrictablebest{0.2279} & \metrictablebest{7.8294} & \metrictablebest{0.1609} \\

\midrule

\multirow{6}{*}{\shortstack{
  \textbf{WorldStrat~\cite{cornebise2022open}}\\
  \textbf{4$\times$}
}}
& Bicubic
& 26.5144 & 49.4994 & \metrictablethird{0.6939} & 0.4600
& 0.8153 & 0.3018 & 147.3418 & 1.0935 \\
& ESRGAN~\cite{wang2019esrgan}
& \metrictablesecond{30.6816} & \metrictablesecond{13.3665} & \metrictablesecond{0.7261} & \metrictablebest{0.1791}
& \metrictablebest{0.9338} & \metrictablebest{0.1463} & \metrictablebest{60.6717} & \metrictablethird{0.4234} \\
& StableSR~\cite{wang2024exploiting}
& 17.8347 & 83.4557 & 0.3745 & 0.4400
& 0.8523 & 0.2712 & 121.5909 & \metrictablesecond{0.2331} \\
& DiffFuSR~\cite{sarmad2025difffusr}
& 25.8829 & 50.7542 & 0.6640 & 0.2892
& 0.8731 & 0.2335 & 99.4196 & 0.4404 \\
& Ours (1-step)
& \metrictablebest{30.7708} & \metrictablebest{12.4286} & \metrictablebest{0.7318} & \metrictablethird{0.2543}
& \metrictablethird{0.9052} & \metrictablethird{0.1853} & \metrictablethird{78.2471} & 0.4803 \\
& Ours
& \metrictablethird{29.8346} & \metrictablethird{14.6444} & 0.6936 & \metrictablesecond{0.2277}
& \metrictablesecond{0.9212} & \metrictablesecond{0.1585} & \metrictablesecond{64.2672} & \metrictablebest{0.1523} \\

\midrule

\multirow{12}{*}{\shortstack{
  \textbf{GeoSR-Bench~\cite{li2026beyond}}\\
      \textbf{16$\times$} \\
      \textbf{(Mean across sub-datasets)}
  }}
& Bicubic
& 11.8783 & 3.6478 & 0.3087 & 0.9735
& 0.6797 & 0.4643 & 286.5953 & 2.7336 \\
& ESRGAN~\cite{wang2019esrgan}
& 16.0623 & 2.2022 & 0.3221 & 0.6392
& \metrictablethird{0.8379} & 0.3273 & 189.5050 & 2.4286 \\
& ATD~\cite{zhang2024transcending}
& \metrictablesecond{20.7541} & \metrictablesecond{1.4207} & 0.4225 & 0.8756
& 0.7809 & 0.3170 & 235.4877 & 2.1820 \\
& RGT~\cite{chen2024recursive}
& \metrictablebest{20.9458} & \metrictablebest{1.3861} & \metrictablebest{0.4288} & 0.8538
& 0.7707 & 0.3228 & 227.2948 & \metrictablethird{2.1142} \\
& CFAT~\cite{ray2024cfat}
& \metrictablethird{20.7267} & 1.4334 & \metrictablethird{0.4229} & 0.8853
& 0.7643 & 0.3366 & 241.8439 & 2.3193 \\
& CAMixer~\cite{wang2024camixersr}
& 20.6724 & \metrictablethird{1.4320} & \metrictablesecond{0.4233} & 0.8721
& 0.7783 & 0.3326 & 243.6994 & 2.2454 \\
& SRNO~\cite{wei2023super}
& 20.6899 & 1.4381 & 0.4228 & 0.8583
& 0.7498 & 0.3539 & 243.6044 & 2.5021 \\
& BiDiff~\cite{chen2024binarized}
& 13.7191 & 3.1274 & 0.3436 & 0.6627
& 0.7429 & 0.4639 & 263.0994 & 3.1992 \\
& UPSR~\cite{zhang2025uncertainty}
& 19.0485 & 1.6233 & 0.3927 & \metrictablethird{0.6227}
& 0.7842 & 0.3246 & 227.2094 & 2.3461 \\
& SeD~\cite{li2024sed}
& 19.5882 & 1.5964 & 0.3741 & \metrictablesecond{0.5487}
& \metrictablesecond{0.8461} & \metrictablethird{0.2745} & \metrictablethird{178.3590} & 2.2477 \\
& Ours (1-step)
& 18.6677 & 1.6868 & 0.4115 & 0.8239
& 0.8046 & \metrictablesecond{0.2728} & \metrictablesecond{171.8096} & \metrictablesecond{1.8654} \\
& Ours
& 18.3613 & 1.7746 & 0.3532 & \metrictablebest{0.5348}
& \metrictablebest{0.9374} & \metrictablebest{0.1552} & \metrictablebest{92.6667} & \metrictablebest{0.2122}\\
\bottomrule
\end{tabular}
}
\label{tab:flow_sr_metrics}
\vspace{-3mm}
\end{table*}


\vspace{-3mm}
\paragraph{Baselines.}
We select baselines covering the main families of generative super-resolution. ESRGAN~\cite{wang2019esrgan} is an adversarial baseline, while StableSR~\cite{wang2024exploiting} is a diffusion baseline that, like our method, generates in a learned latent space instead of pixels. We train both on fMoW-Sentinel and WorldStrat at matched resolution and scale factor. We further compare against a diffusion-based generative model designed for each sensor pairing using released checkpoints: DiffusionSat~\cite{khanna2024diffusionsat} on fMoW-Sentinel, which super-resolves a $256$\,px $10$-band input to $512$\,px RGB conditioned on target GSD, and DiffFuSR~\cite{sarmad2025difffusr} on WorldStrat, which super-resolves $64$\,px Sentinel-2 RGB to $256$\,px. On GeoSR-Bench we compare against the benchmark's nine baselines: ATD~\cite{zhang2024transcending}, RGT~\cite{chen2024recursive}, CFAT~\cite{ray2024cfat}, CAMixerSR~\cite{wang2024camixersr}, SRNO~\cite{wei2023super}, BiDiff~\cite{chen2024binarized}, UPSR~\cite{zhang2025uncertainty}, SeD~\cite{li2024sed} and ESRGAN~\cite{wang2019esrgan}. We run all  GeoSR-Bench baselines with released checkpoints (details in Appendix~\ref{sec:appendix_baselines}). Bicubic upsampling is also reported on every dataset as a trivial lower bound. For all the baseline datasets, we finetune our base model at the matching resolution (details in Appendix~\ref{sec:appendix_training_details}).
\vspace{-3mm}
\paragraph{Metrics.}
We assess each generated image along two complementary axes: fidelity to the paired high-resolution target, and perceptual, semantic and distributional realism.
For \emph{per-sample spatial and spectral fidelity} we report PSNR, ERGAS~\cite{wald2000quality} and SSIM~\cite{wang2004image}. For \emph{perceptual quality}, we report LPIPS~\cite{zhang2018unreasonable} and DreamSim~\cite{fu2023dreamsim} and for \emph{semantic agreement} we report the CLIP~\cite{radford2021learning, wolters2023zooming} image--image similarity.
For \emph{distributional realism} we report FID~\cite{heusel2017gans} and CMMD~\cite{jayasumana2024rethinking}. At the SR factors we target, SR is heavily under-constrained by the LR observation. Pixel-aligned metrics such as PSNR, ERGAS and SSIM tend to favor blurry outputs and do not align with human preference~\cite{wolters2023zooming}. We therefore treat LPIPS, CLIP, DreamSim, FID and CMMD as the primary measures of image quality, reporting PSNR, SSIM and ERGAS for completeness.

\section{Results}
\label{sec:results}
\vspace{-3mm}
\paragraph{Super-resolution quality.} Figures~\ref{fig:teaser} and~\ref{fig:qualitative_comparison} show representative generations on
fMoW-Sentinel at $11.1$--$25.6\times$ SR. DiffusionSat and StableSR hallucinate
semantically inaccurate structures and miss fine detail, while our generations
are visually sharper and have improved perceptual (LPIPS) and semantic (CLIP) scores.
Appendix~\ref{sec:additional_results} presents additional qualitative samples from all datasets.

\Cref{tab:flow_sr_metrics} presents SR quality metrics for fMoW-Sentinel, WorldStrat and GeoSR-Bench datasets. 
On high-factor SR on fMoW-Sentinel (up to $29.5\times$) and moderate factor SR on GeoSR-Bench ($16\times$), we achieve the highest perceptual, semantic and distributional alignment among compared methods,
outperforming baselines on all metrics except PSNR, ERGAS and SSIM. 
At the highest factors on fMoW-Sentinel, ESRGAN and StableSR achieve better pixel-aligned metrics despite significantly worse visual performance (\Cref{fig:qualitative_comparison}), indicating that these metrics do not align well with visual quality. We also show our 1-step method improves over or matches these baselines on pixel-aligned metrics at the cost of perceptual and semantic quality, by generating the conditional mean rather than a sharp sample (qualitative samples for 1-step sampling in Appendix~\ref{sec:additional_results}).

At the small SR factor of $4\times$ on WorldStrat~\cite{cornebise2022open}, the
LR input constrains most of the output and the benefit of a generative prior is
reduced; bicubic upsampling alone outperforms StableSR~\cite{wang2024exploiting}
and DiffFuSR~\cite{sarmad2025difffusr} on pixel-aligned metrics. ESRGAN, a
pixel-space adversarial method, leads on LPIPS, CLIP, DreamSim and FID. Our multi-step model is second on all four and best on CMMD. Our 1-step sampling
attains the best PSNR, ERGAS and SSIM, exceeding ESRGAN on all three. The gap between our two rows isolates the effect of sampling: one step recovers
pixel fidelity while multiple steps produce sharper detail, both using the same model. Among methods generating in a learned latent space, ours leads by
a wide margin on every metric.
Per-dataset metrics for GeoSR-Bench~\cite{li2026beyond} are presented in Appendix ~\ref{sec:additional_results}.

\vspace{-3mm}
\paragraph{Ablation on GSD control.} Conditioning our model on source/target GSD and augmenting training data allows controlling the GSD of generated images. \Cref{fig:gsd_qualitative} presents an example of continuous GSD control (more in Appendix~\ref{sec:additional_results}) showing our full method renders the same scene accurately across a range of target GSDs. DiffusionSat does not follow the target GSD and produces equally sharp images at every target resolution while our model trained without augmentation degrades when the target GSD leaves the narrow band covered by the sensor pairs. \Cref{fig:gsd_qualitative} (top-right) also shows how our full method retains high perceptual quality (measured by LPIPS) as the target GSD is increased while DiffusionSat and our method without augmentation degrade.

\vspace{-3mm}
\paragraph{Ablation on decoder adaptation.}
We adapt our decoder to match the characteristics of the target sensor. In \Cref{tab:decoder_adaptation}, we show the effect of this on super-resolution on the WorldStrat dataset. Simply finetuning the decoder improves all the metrics on SR, indicating that the DINOv2 latent space retains semantic information from satellite sensor images, but requires an adapted decoder for pixel reconstruction.

\begin{table}[htbp!]
    \centering
    \caption{\textbf{Decoder adaptation for WorldStrat.} 
    Fine-tuning the RAE decoder on target sensor images yields large improvement across all image metrics on SR, implying that the DINOv2 latent space retains semantic information from satellite sensors but requires an adapted decoder for pixel reconstruction.}
    \resizebox{0.4\textwidth}{!}{
        \begin{tabular}{l|cc}
        \toprule
        Metric & RAE decoder & Fine-tuned decoder \\
        \midrule
        PSNR $\uparrow$       
        & 25.475 & \textbf{29.835} \\
        ERGAS $\downarrow$    
        & 22.930 & \textbf{14.644} \\
        SSIM $\uparrow$       
        & 0.5516  & \textbf{0.6936} \\
        LPIPS $\downarrow$    
        & 0.2951  & \textbf{0.2277} \\
        CLIP $\uparrow$       
        & 0.8513  & \textbf{0.9212} \\
        DreamSim $\downarrow$ 
        & 0.2215  & \textbf{0.1585} \\
        FID $\downarrow$      
        & 83.987 & \textbf{64.267} \\
        CMMD $\downarrow$     
        & 0.4003  & \textbf{0.1523} \\
        \bottomrule
        \end{tabular}          
    }
    \label{tab:decoder_adaptation}
\end{table}

\begin{figure}[htbp!]
    \centering
    \includegraphics[width=\linewidth]{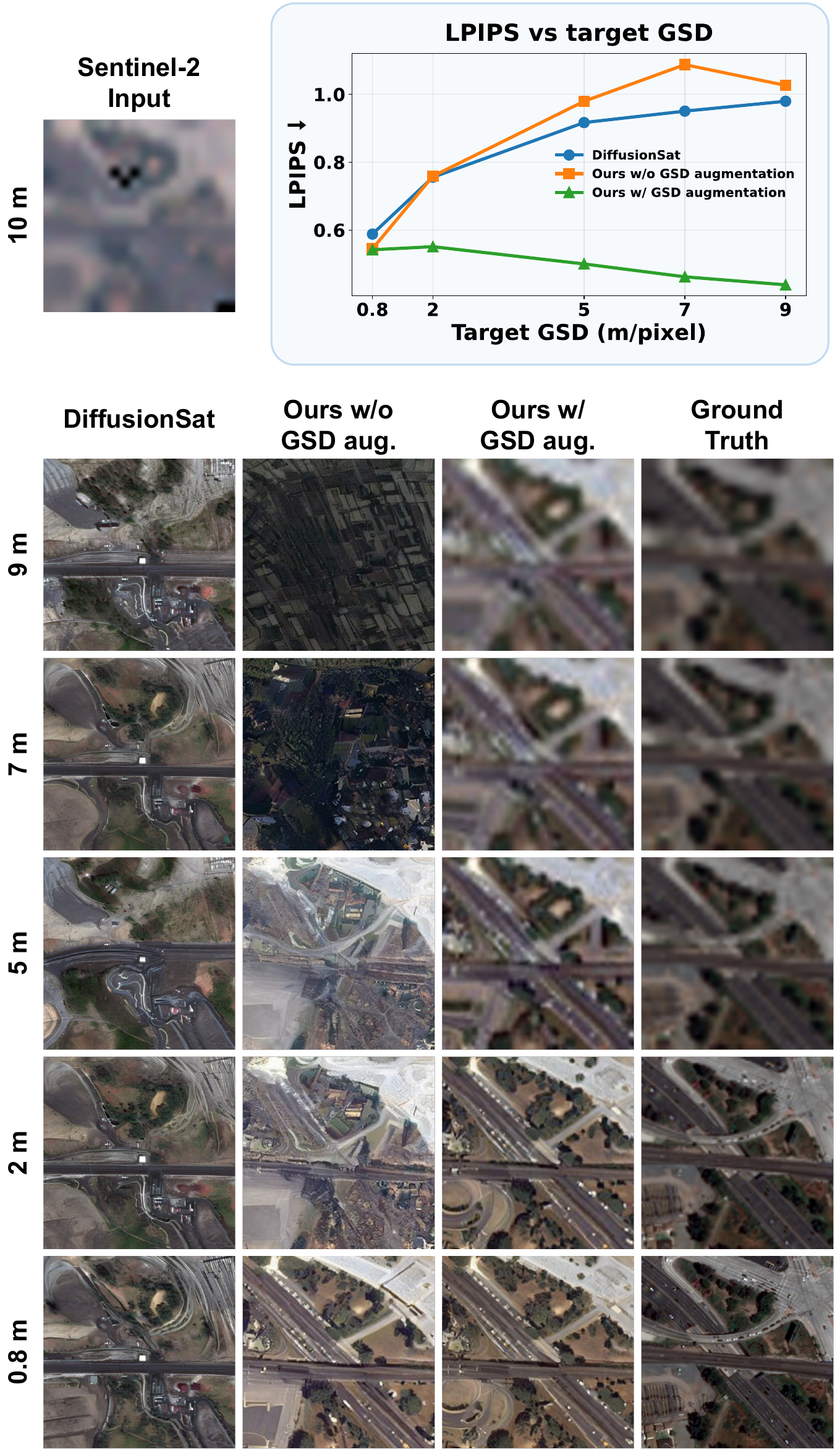}
    \caption{\textbf{Generation at varying Ground Sampling Distance (GSD).} 
    GSD augmentation lets our model generate at the requested level of detail, while DiffusionSat ignores the target GSD and our model without augmentation degrades outside the range covered by sensor pairs. The plot shows LPIPS against target GSD over 100 random samples: larger target GSDs are easier, yet models trained on real pairs alone degrade on these out-of-distribution targets. All results use $200$\,m regions at $256$\,px with the input fixed at $10$\,m/px, yielding a minimum GSD of ${\approx}0.8$\,m.
    }
    \label{fig:gsd_qualitative}
    \vspace{-2mm}
\end{figure}


\section{Limitations and Future Work}
Our method generates in a representation space rather than in pixels. While this
improves semantic and perceptual quality, pixel alignment suffers, particularly
at small SR factors where the LR observation already constrains most of the
output. 
This trade-off is partly controllable at inference: one-step sampling returns the conditional mean and recovers pixel-aligned metrics.
However, the DINOv2 encoder represents images as patch tokens, compressing fine detail below the patch scale and bounding how much
pixel-level detail the decoder can reconstruct. Future work could add a
pixel-space residual to improve fidelity. Our framework could
also be extended to stronger encoders such as DINOv3~\cite{simeoni2025dinov3}, or to features from
multiple encoder layers rather than the final layer
alone~\cite{singh2026raev2, lei2026superresolution}.

\section{Conclusion}
We introduced~\ourmethod, a generative framework for large-factor and continuous-scale Sentinel-2 image super-resolution. By leveraging the rich semantic latent space of DINOv2, we perform SR at up to $29.5\times$, achieving state-of-the-art perceptual, semantic and distributional quality on fMoW-Sentinel and GeoSR-Bench, and improving over other latent-space methods at $4\times$ on WorldStrat. GSD conditioning and scale-augmented training enable a single model to generate imagery at a continuous range of target resolutions. Together, these offer a promising route to high-resolution imagery at the coverage and revisit rate of Sentinel-2.
\clearpage
\section*{Acknowledgments}
\label{sec:acknowledgments}
This work was done during an internship at Systems and Technology Research (STR) and supported, in whole or part, by the Gates Foundation with grant number INV-085764. The conclusions and opinions expressed in this work are those of the author(s) alone and shall not be attributed to the Foundation. Under the grant conditions of the Foundation, the Manuscript is available with a Creative Commons Attribution 4.0 License.
We also thank Ritwik Gupta for helpful discussions and feedback on this work.

\section*{Data Availability Statement}
\label{sec:data_availability_statement}
All data used for training and evaluation is publicly available. Sentinel-2 imagery paired with Functional Map of the World imagery (fMoW-Sentinel)~\cite{christie2018functional,cong2022satmae} is available from the Stanford Digital Repository at \url{https://purl.stanford.edu/vg497cb6002}. The WorldStrat dataset~\cite{cornebise2022open} is available from Zenodo at \url{https://doi.org/10.5281/zenodo.6810791}. GeoSR-Bench~\cite{li2026beyond} and its constituent datasets are available as described in \url{https://arxiv.org/abs/2605.00310}. All datasets are used under their original licenses, with the data splits described in Section 4.

\section*{LLM Usage Statement}
LLMs were used to assist with literature search, code development and debugging, and for drafting and editing  the manuscript text and figures (Codex and Claude code). The authors reviewed and revised all the generated material and take full responsibility for the presented content. 

{
    \small
    \bibliographystyle{ieeenat_fullname}
    \bibliography{main}
}
\clearpage
\appendix{}
\section{Appendix}

\localtableofcontents

\subsection{Implementation and training details}
\label{sec:appendix_training_details}

\ourmethod{} pairs a frozen DINOv2~\cite{oquab2024dinov2} ViT-B/14 encoder with
an RAE~\cite{zheng2026diffusion} ViT-XL/16 decoder, and parameterizes the flow
field with a DiT backbone and DDT head~\cite{peebles2023scalable,wang2026ddt}.
Inputs are resized internally so the encoder and decoder patch grids agree: a
canvas of $S$ px is resized to $\tfrac{7}{8}S$ before the encoder, yielding an
$h \times w$ token grid with $h = w = S/16$, which the decoder maps back to $S$
px. The latent dimension, counting the scalar coordinates of the target latent
and excluding the conditioning features, is therefore $d = 768\,hw$: $16 \times 16$
($d = 196{,}608$) at $256$\,px, $32 \times 32$ ($d = 786{,}432$) at $512$\,px
and $64 \times 64$ ($d = 3{,}145{,}728$) at $1024$\,px. This sets the
dimension-dependent timestep shift $\alpha = \sqrt{d/4096}$ used in training and
inference (Equation~\ref{eq:timesteps}) to $6.93$, $13.86$ and $27.71$ respectively. The
backbone comprises 28 transformer blocks of width 768, followed by a 6-block
prediction head of width 2048; both use 16 attention heads per block, RMSNorm
and SwiGLU feed-forward layers. A two-layer MLP with hidden width 128 and SiLU
activation maps the three-dimensional GSD descriptor to the 768-dimensional
conditioning space. Only the flow model is trained for super-resolution; the
encoder stays frozen and the decoder is adapted separately on HR images
(\Cref{sec:decoder}). We evaluate using an exponential moving average (EMA) of
the flow weights with decay $0.9999$.

\paragraph{Flow model training.}
We train a base flow model on fMoW-Sentinel at $256$\,px for 3M iterations,
sampling region sizes of $200$-$1000$\,m and drawing the three
scale-augmentation variants (\Cref{sec:scale_augmentation}) with equal
probability. Every reported model is fine-tuned from this base. For
fMoW-Sentinel we continue at $512$\,px for 660k iterations under the same
recipe, and use the result for all fMoW-Sentinel evaluations. For GeoSR-Bench we
fine-tune that $512$\,px model on the benchmark's $7{,}552$ super-resolution
training scenes for 100k iterations at $1024$\,px. For WorldStrat we instead
fine-tune the $256$\,px base directly for 500k iterations on WorldStrat pairs
($64$\,px source to $256$\,px target). Scale augmentation is disabled for the
GeoSR-Bench and WorldStrat stages. All stages use
AdamW~\cite{loshchilov2019decoupled} with learning rate $5\times10^{-5}$,
$(\beta_1,\beta_2)=(0.9,0.999)$, zero weight decay and batch size 8, except the
$1024$\,px GeoSR-Bench stage which uses batch size 2, and are trained on NVIDIA RTX A6000 and RTX 6000 Ada GPUs.

\paragraph{Decoder training.}
We adapt a separate decoder on the high-resolution training images of each
dataset (\Cref{sec:decoder}). In Equations~\ref{eq:decoder_reconstruction} and~\ref{eq:decoder_loss}, we set
$\tau = 0.8$, $\lambda_{\mathrm{perc}} = 1.0$ and $\lambda_{\mathrm{adv}} =
1.5$. Following RAE~\cite{zheng2026diffusion}, the adaptive weight
$w_{\mathrm{adapt}}$ balances the reconstruction and adversarial gradients,
\begin{equation}
  w_{\mathrm{adapt}} = \mathrm{sg}\!\left[
    \mathrm{clip}_{[0,\,w_{\max}]}\!\left(
      \frac{\|\nabla_{\phi^*}\mathcal{L}_{\mathrm{rec}}\|_2}
           {\|\nabla_{\phi^*}\mathcal{L}_{\mathrm{adv}}\|_2 + \varepsilon}
    \right)\right],
\end{equation}
where $\phi^*$ denotes the weights of the decoder's final prediction layer,
$\mathrm{sg}$ stops gradients through the weight, and $w_{\max} = 10^{4}$. We
optimize the decoder with the $L_1$ and perceptual losses alone for 1{,}000
steps, then enable adversarial supervision and alternate decoder and
discriminator updates. 
All decoder finetuning uses
AdamW~\cite{loshchilov2019decoupled} with peak learning rate $2\times10^{-5}$,
$(\beta_1,\beta_2)=(0.9,0.95)$, zero weight decay and batch size 16, except the
$1024$\,px GeoSR-Bench stage which uses batch size 8. The learning rate has cosine decay to $10^{-5}$ for fMoW-Sentinel and WorldStrat, while for GeoSR-Bench, the cosine decay is until $10^{-6}$. The decoder is trained for $80$k, $50$k and $10$k steps for fMoW-Sentinel, WorldStrat and GeoSR-Bench respectively, with the cutoffs determined by convergence and training budgets.

\paragraph{Inference.}
We integrate the ODE with Euler steps on the same dimension-dependent timestep
grid used during training, following RAE~\cite{zheng2026diffusion}:
\begin{equation}
  t_i = 1 - \frac{\alpha\,(1 - i/K)}{1 + (\alpha - 1)(1 - i/K)},
  \label{eq:timesteps}
\end{equation}
for $i = 0,\dots,K$. We use $K = 50$ by default and
$K = 1$ for the one-step variant. Decoded RGB outputs are clipped to $[0,1]$.

\subsection{Baseline details}
\label{sec:appendix_baselines}

\paragraph{ESRGAN.}
  We initialize from the released $4\times$ ESRGAN~\cite{wang2019esrgan}
  generator pretrained on DF2K and OST, and fine-tune separate models
  for fMoW-Sentinel and WorldStrat. 
  For fMoW-Sentinel, we sample footprints of $200$-$1000$\,m with conditioning
images rendered at $128\times128$ and paired with $512\times512$ targets;
WorldStrat uses native $64\times64$ inputs and $256\times256$ targets over a
$640$\,m footprint.
  Training comprises an $L_1$ reconstruction stage followed by
  joint reconstruction, perceptual, and adversarial
  training. The two stages run for $20$k and $100$k iterations
  on fMoW-Sentinel, and $10$k and $40$k iterations on WorldStrat.
  During adversarial training, the $L_1$, VGG-19 perceptual, and
  adversarial loss weights are $0.01$, $1.0$, and $0.005$,
  respectively. Both stages use the Adam optimizer with batch size $8$ and
  an initial learning rate of $5\times10^{-5}$, halved at $50\%$ and $80\%$ of each stage. 

  \paragraph{StableSR.}
  We initialize from the released $512$\,px
  StableSR~\cite{wang2024exploiting} checkpoint,
  and adapt separate models to fMoW-Sentinel and WorldStrat.
  We train rank-$16$ LoRA adapters in the diffusion U-Net's
  attention projections together with the structural conditioning
  and SPADE modules, keeping the remaining pretrained parameters
  fixed. Adaptation uses the noise-prediction objective with
  empty text conditioning for $30$k iterations on fMoW-Sentinel
  and $10$k iterations on WorldStrat.
  We use AdamW with batch size $8$, learning rates of $10^{-4}$
  for the LoRA adapters and $10^{-5}$ for the conditioning
  modules, and weight decay $0.01$.
  StableSR operates internally at $512\times512$: conditioning
  images are bicubically enlarged to this resolution, as are
  WorldStrat targets during training. WorldStrat predictions
  are resized to $256\times256$ for evaluation.
  Inference uses $200$ DDPM steps.

\paragraph{DiffusionSat.}
  We use the released DiffusionSat~\cite{khanna2024diffusionsat} fMoW
super-resolution model and code, comprising a pretrained satellite diffusion backbone and
its super-resolution ControlNet. We retain its ten-band Sentinel-2 conditioning and per-band preprocessing. Conditioning images are rendered at
$256\times256$ and RGB outputs generated at $512\times512$. Inference uses the
UniPC multistep scheduler with $50$ steps, guidance scale $1.0$ and ControlNet
conditioning scale $1.0$. DiffusionSat conditions on acquisition
metadata, so we supply the source and target GSD; the target GSD
  reflects the physical extent of the evaluated crop, while the
  source GSD metadata remains $10$\,m. 

  \paragraph{DiffFuSR.}
  For WorldStrat, we evaluate DiffFuSR~\cite{sarmad2025difffusr} using its released
  WorldStrat checkpoint and the checkpoint's inference configuration.
  The model receives native $64\times64$ Sentinel-2 RGB crops
  and produces $256\times256$ outputs.

  \paragraph{GeoSR-Bench baselines.}
  We evaluate the released task-adapted checkpoints for ATD,
  RGT, CFAT, CAMixer, SRNO, and BiDiff using the
  GeoSR-Bench~\cite{li2026beyond} implementations and their
  model-specific input preprocessing.
  We retain the released spectral interfaces and compute image
  quality metrics on RGB outputs.

  For ESRGAN~\cite{wang2019esrgan}, SeD~\cite{li2024sed}, and
  UPSR~\cite{zhang2025uncertainty}, the released models require
  two successive $4\times$ stages to achieve $16\times$
  super-resolution, but the task-specific first-stage checkpoints
  are unavailable. We therefore use the released general
  first-stage weights for ESRGAN and SeD, retaining their
  task-specific second stages. For UPSR, we use the released ATD first-stage with its task-specific second stage. 
  All GeoSR-Bench comparisons use the same $400$ held-out scenes
  per task-dataset.

\subsection{Downstream task performance: GeoSR-Bench}
\label{sec:appendix_downstream}

GeoSR-Bench~\cite{li2026beyond} evaluates super-resolved imagery by the
performance of downstream predictors trained and tested on it, rather than by
image quality alone. We follow this protocol on all five task datasets,
evaluating on the 400 held-out scenes per task with UNet, SegFormer and Swin
predictors. For the baselines we use the predictor models released with
GeoSR-Bench; for our outputs we train predictors under the same recipe and
report mean and standard deviation over three seeds.
\Cref{tab:geosr-downstream-metrics} reports the result, with the native
Sentinel-2 input (S2) and the NAIP reference as lower and upper bounds. The
released predictors take four bands (RGB and NIR), while our outputs are RGB
only.

No method approaches the NAIP reference in downstream task performance. Super-resolution is also
not uniformly beneficial: RGT~\cite{chen2024recursive} is the strongest
baseline, improving on the Sentinel-2 input in 11 of the fifteen
task-predictor combinations, while several other methods improve in only a
few. On USBuildings with the Swin predictor, no super-resolution method matches
the Sentinel-2 input itself.

We find that downstream task performance can be roughly predicted by
pixel-alignment, and not by perceptual, semantic or distributional metrics. Our 1-step
model is weaker on perceptual, semantic and distributional metrics while being
stronger on pixel-aligned metrics, and it outperforms our default 50-step model
on most downstream tasks. The exception is CHM-NAIP, where the $50$-step model is better with all three predictors. RGT shows the same pattern: it attains the best PSNR,
ERGAS and SSIM among all compared methods while trailing the generative methods on LPIPS and CLIP, with visibly poor reconstructions
(\Cref{fig:geosr_qualitative}).

We therefore do not claim downstream gains for \ourmethod. The improvements
reported in \Cref{tab:flow_sr_metrics} are in perceptual, semantic and
distributional quality, and \Cref{tab:geosr-downstream-metrics} shows that these do not
transfer to dense pixel-level prediction. This is consistent with GeoSR-Bench's
own finding that fidelity metrics correlate weakly with downstream
utility~\cite{li2026beyond}.

\begin{table*}[t]
\centering
\caption{\textbf{GeoSR-Bench downstream tasks (Sentinel-2 $\rightarrow$ NAIP).} We compare our method against the released GeoSR-Bench baselines~\cite{li2026beyond}, with Sentinel-2 (S2) and NAIP as the low and high resolution references. \underline{Underlined} cells improve over S2. The improvements of our method in whole-image perceptual and semantic metrics (\Cref{tab:geosr-sr-metrics-by-task}) do not translate well to pixel-level segmentation and regression: RGT~\cite{chen2024recursive} has poor visual quality (\Cref{fig:geosr_qualitative}) yet is the strongest baseline on most tasks, and several methods do not improve over S2 on many tasks. This suggests that SR is not uniformly beneficial for downstream tasks, consistent with GeoSR-Bench, which finds that fidelity metrics correlate weakly with downstream utility and that several SR models under-perform the native low-resolution input on some tasks. Baselines use the released four-band (RGB+NIR) predictors from a single run; ours use RGB and report mean $\pm$ std over three predictor seeds. All scores use the full 400-scene test split. \metrictablebest{Best}, \metrictablesecond{second} and \metrictablethird{third} best are ranked among SR methods.}
\resizebox{\textwidth}{!}{%
\begin{tabular}{llccccccccccccc}
\toprule
Dataset (metric) & Predictor & S2 & ATD~\cite{zhang2024transcending} & RGT~\cite{chen2024recursive} & CFAT~\cite{ray2024cfat} & CAMixer~\cite{wang2024camixersr} & SRNO~\cite{wei2023super} & BiDiff~\cite{chen2024binarized} & UPSR~\cite{zhang2025uncertainty} & SeD~\cite{li2024sed} & ESRGAN~\cite{wang2019esrgan} & Ours (50-step) & Ours (1-step) & NAIP \\
\midrule
\multirow{3}{*}{\shortstack[l]{USBuildings\\(F1 $\uparrow$)}} & UNet & 0.2994 & \underline{0.3722} & \metrictablebest{\underline{0.4493}} & \underline{0.3446} & \metrictablesecond{\underline{0.4073}} & \underline{0.3746} & 0.2710 & 0.0755 & \metrictablethird{\underline{0.4024}} & 0.1468 & \underline{0.3305} $\pm$ 0.0230 & \underline{0.4008} $\pm$ 0.0294 & 0.8196 \\
 & SegFormer & 0.1061 & \underline{0.4161} & \metrictablebest{\underline{0.4910}} & \underline{0.3866} & \metrictablethird{\underline{0.4280}} & \underline{0.3785} & \underline{0.3265} & 0.0934 & \metrictablesecond{\underline{0.4420}} & \underline{0.1520} & \underline{0.3322} $\pm$ 0.0247 & \underline{0.3989} $\pm$ 0.0060 & 0.8164 \\
 & Swin & 0.5492 & 0.4480 & \metrictablebest{0.5028} & \metrictablesecond{0.4786} & 0.4643 & 0.4344 & 0.3673 & 0.0792 & \metrictablethird{0.4683} & 0.1745 & 0.3372 $\pm$ 0.0224 & 0.4171 $\pm$ 0.0200 & 0.8200 \\
\midrule
\multirow{3}{*}{\shortstack[l]{RoadDetection\\(F1 $\uparrow$)}} & UNet & 0.5719 & 0.5065 & \metrictablebest{\underline{0.6309}} & 0.5349 & 0.5357 & 0.5241 & 0.3055 & 0.1415 & 0.5093 & 0.0653 & \metrictablethird{0.5705 $\pm$ 0.0086} & \metrictablesecond{\underline{0.5832} $\pm$ 0.0104} & 0.8552 \\
 & SegFormer & 0.4242 & \underline{0.5808} & \metrictablebest{\underline{0.6310}} & \underline{0.5827} & \underline{0.5452} & \underline{0.5337} & \underline{0.4247} & 0.2083 & \underline{0.5079} & 0.1271 & \metrictablethird{\underline{0.5829} $\pm$ 0.0125} & \metrictablesecond{\underline{0.6239} $\pm$ 0.0022} & 0.8553 \\
 & Swin & 0.6595 & \metrictablethird{0.6221} & \metrictablebest{\underline{0.6870}} & 0.6201 & 0.6200 & 0.5986 & 0.4865 & 0.3538 & 0.5885 & 0.2992 & 0.5885 $\pm$ 0.0105 & \metrictablesecond{0.6284 $\pm$ 0.0033} & 0.8665 \\
\midrule
\multirow{3}{*}{\shortstack[l]{VermontLC\\(Mean F1 $\uparrow$)}} & UNet & 0.3427 & \underline{0.3452} & \metrictablethird{\underline{0.3650}} & 0.3156 & \underline{0.3461} & 0.3251 & 0.2516 & 0.1988 & 0.3286 & 0.2763 & \metrictablebest{\underline{0.3841} $\pm$ 0.0046} & \metrictablesecond{\underline{0.3830} $\pm$ 0.0073} & 0.4250 \\
 & SegFormer & 0.3270 & \underline{0.3737} & \metrictablethird{\underline{0.3907}} & \underline{0.3759} & \underline{0.3681} & \underline{0.3458} & 0.3259 & 0.1846 & \underline{0.3798} & 0.2959 & \metrictablesecond{\underline{0.4019} $\pm$ 0.0012} & \metrictablebest{\underline{0.4335} $\pm$ 0.0023} & 0.5171 \\
 & Swin & 0.4394 & 0.4248 & \metrictablebest{\underline{0.4738}} & 0.3869 & \metrictablesecond{\underline{0.4457}} & 0.4096 & 0.3618 & 0.2198 & 0.4295 & 0.3307 & 0.4207 $\pm$ 0.0056 & \metrictablethird{\underline{0.4409} $\pm$ 0.0114} & 0.5854 \\
\midrule
\multirow{3}{*}{\shortstack[l]{ChesapeakeRSC\\(Mean F1 $\uparrow$)}} & UNet & 0.3629 & 0.3031 & \metrictablebest{0.3312} & 0.3019 & 0.3044 & 0.2915 & 0.2462 & 0.1430 & 0.2494 & 0.2342 & \metrictablethird{0.3047 $\pm$ 0.0052} & \metrictablesecond{0.3200 $\pm$ 0.0039} & 0.4301 \\
 & SegFormer & 0.2813 & \metrictablesecond{\underline{0.3529}} & \metrictablebest{\underline{0.3616}} & \underline{0.3355} & \underline{0.3339} & \underline{0.3310} & \underline{0.2864} & 0.1282 & \underline{0.2878} & 0.2538 & \underline{0.3283} $\pm$ 0.0072 & \metrictablethird{\underline{0.3400} $\pm$ 0.0083} & 0.4771 \\
 & Swin & 0.3879 & \metrictablesecond{\underline{0.3978}} & \metrictablebest{\underline{0.4001}} & 0.3876 & 0.3749 & \metrictablethird{\underline{0.3919}} & 0.3147 & 0.1802 & 0.3404 & 0.2881 & 0.3439 $\pm$ 0.0150 & 0.3496 $\pm$ 0.0087 & 0.5273 \\
\midrule
\multirow{3}{*}{\shortstack[l]{CHM-NAIP\\(MAE $\downarrow$, $\times10^{-2}$)}} & UNet & 1.9559 & 2.1368 & \metrictablebest{\underline{1.7810}} & 1.9639 & \underline{1.9290} & 2.0057 & 3.3756 & \metrictablethird{\underline{1.9226}} & \metrictablesecond{\underline{1.7870}} & 3.6294 & 2.6018 $\pm$ 0.3267 & 3.7817 $\pm$ 0.5658 & 1.7538 \\
 & SegFormer & 1.8487 & 4.0452 & 7.9354 & 16.2519 & \metrictablethird{2.3012} & 3.8024 & 4.3219 & \metrictablebest{\underline{1.7575}} & 2.8775 & 2.3958 & \metrictablesecond{2.1667 $\pm$ 0.3554} & 2.5408 $\pm$ 0.6816 & 1.3004 \\
 & Swin & 2.0839 & 2.4818 & 2.4135 & \metrictablebest{\underline{1.7424}} & \metrictablesecond{\underline{1.8962}} & 3.0847 & \underline{2.0772} & 2.7226 & \metrictablethird{\underline{2.0122}} & 2.4904 & 2.8804 $\pm$ 0.7161 & 3.1415 $\pm$ 1.1226 & 1.8100 \\
\bottomrule
\end{tabular}}
\label{tab:geosr-downstream-metrics}
\end{table*}

\subsection{Additional results}
\label{sec:additional_results}
\begin{figure*}[htbp!]
    \centering
    \includegraphics[width=\linewidth]{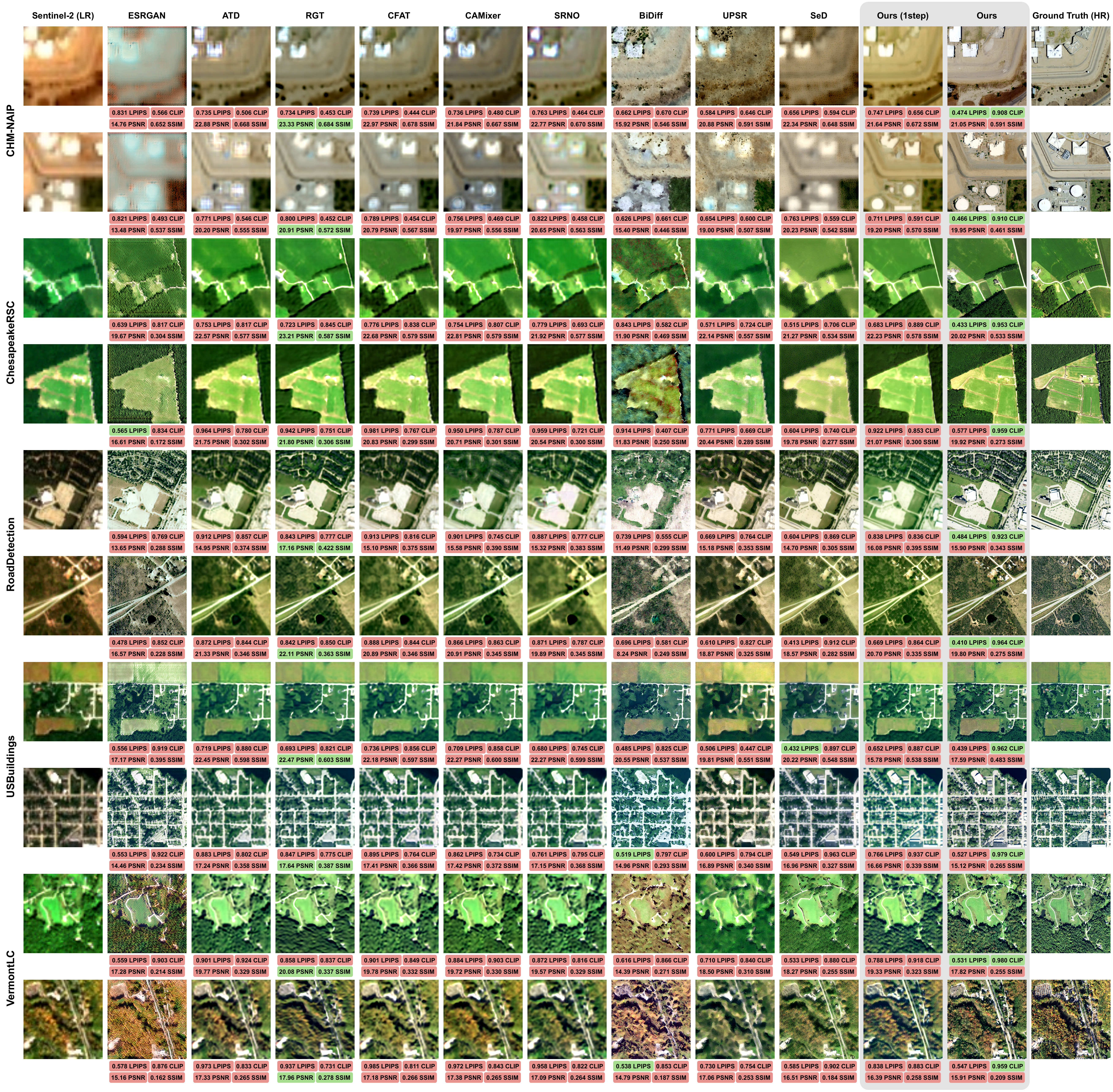}
    \caption{\textbf{Qualitative results on the GeoSR-Bench dataset ($16\times$ SR).} We show two representative samples from each task-specific dataset. We also show two variants of our method: \textit{Ours (1-step)} and \textit{Ours}. Our 1-step method improves pixel fidelity (PSNR/SSIM) at the cost of perceptual and semantic quality. Best viewed zoomed in to see fine details. The images have been normalized to $[0,~1]$ for visualization.}
    \label{fig:geosr_qualitative}
\end{figure*}

\paragraph{GeoSR-Bench per-dataset metrics.}
\Cref{tab:geosr-sr-metrics-by-task} reports per-dataset metrics for GeoSR-Bench~\cite{li2026beyond}. The findings from the summary (\Cref{tab:flow_sr_metrics}) generally hold in each dataset. Our method yields improved perceptual, semantic and distributional quality compared to baselines, while regression-based methods yield better pixel-alignment. \Cref{fig:geosr_qualitative} shows visual examples from each of the GeoSR-Bench datasets.

\begin{table*}[t]
\centering
\caption{\textbf{Image quality metrics for each GeoSR-Bench task dataset.} The \metrictablebest{best}, \metrictablesecond{second best} and \metrictablethird{third best} results are highlighted in each group.}
\resizebox{0.85\textwidth}{!}{
\begin{tabular}{c|l|cccccccc}
\toprule
\textbf{Dataset} & \textbf{Method} & PSNR~$\uparrow$ & ERGAS~$\downarrow$ & SSIM~$\uparrow$ & LPIPS~$\downarrow$ & CLIP~$\uparrow$ & DreamSim~$\downarrow$ & FID~$\downarrow$ & CMMD~$
  \downarrow$\\
\midrule
\multirow{12}{*}{\shortstack{
\textbf{GeoSR-Bench~\cite{li2026beyond}}\\
\textbf{USBuildings}\\
\textbf{(16$\times$)}
}}
& Bicubic & 9.7784 & 3.9826 & 0.2760 & 0.9218 & 0.7475 & 0.3871 & 268.6064 & 2.1106 \\
   & ESRGAN~\cite{wang2019esrgan} & 16.5731 & 1.8883 & 0.3099 & 0.5363 & \metrictablethird{0.9092} & 0.1568 & \metrictablesecond{128.0355} & \metrictablethird{1.2480} \\
   & ATD~\cite{zhang2024transcending} & \metrictablethird{19.7848} & \metrictablesecond{1.3252} & 0.4613 & 0.8086 & 0.8414 & 0.2209 & 231.6556 & 1.6947 \\
   & RGT~\cite{chen2024recursive} & \metrictablebest{19.8561} & \metrictablebest{1.3171} & \metrictablebest{0.4677} & 0.7740 & 0.8119 & 0.2168 & 214.2135 & 1.4214 \\
   & CFAT~\cite{ray2024cfat} & 19.7321 & 1.3350 & 0.4618 & 0.8214 & 0.8235 & 0.2306 & 234.5910 & 1.7890 \\
   & CAMixer~\cite{wang2024camixersr} & \metrictablesecond{19.8079} & \metrictablethird{1.3253} & \metrictablesecond{0.4636} & 0.7990 & 0.8307 & 0.2305 & 228.7518 & 1.6742 \\
   & SRNO~\cite{wei2023super} & 19.6411 & 1.3459 & \metrictablethird{0.4627} & 0.7391 & 0.8031 & 0.2493 & 261.7141 & 1.9015 \\
   & BiDiff~\cite{chen2024binarized} & 16.0569 & 2.0412 & 0.3832 & \metrictablethird{0.5275} & 0.8405 & 0.2720 & 235.7340 & 1.7672 \\
   & UPSR~\cite{zhang2025uncertainty} & 18.0178 & 1.5844 & 0.4301 & 0.5733 & 0.7431 & 0.2801 & 218.1794 & 2.0333 \\
   & SeD~\cite{li2024sed} & 18.3525 & 1.5324 & 0.4190 & \metrictablesecond{0.4975} & 0.9040 & \metrictablethird{0.1528} & 131.4034 & 1.4665 \\
   & Ours (1-step) & 17.0214 & 1.8018 & 0.4335 & 0.6965 & \metrictablesecond{0.9102} & \metrictablesecond{0.1349} & \metrictablethird{128.4648} & \metrictablesecond{0.8993} \\
   & Ours & 17.0055 & 1.7993 & 0.3714 & \metrictablebest{0.4614} & \metrictablebest{0.9652} & \metrictablebest{0.0821} & \metrictablebest{67.8813} & \metrictablebest{0.0858} \\
\midrule
\multirow{12}{*}{\shortstack{
\textbf{GeoSR-Bench~\cite{li2026beyond}}\\
\textbf{RoadDetection}\\
\textbf{(16$\times$)}
}}
 & Bicubic & 12.9239 & 3.1988 & 0.3062 & 0.9605 & 0.6787 & 0.4480 & 251.8127 & 2.1380 \\
   & ESRGAN~\cite{wang2019esrgan} & 15.6467 & 2.3961 & 0.2775 & \metrictablethird{0.5772} & \metrictablethird{0.8481} & 0.2671 & 173.1179 & 1.9886 \\
   & ATD~\cite{zhang2024transcending} & \metrictablesecond{18.3091} & \metrictablesecond{1.7368} & 0.3856 & 0.9191 & 0.8204 & 0.2958 & 206.3768 & 1.7360 \\
   & RGT~\cite{chen2024recursive} & \metrictablebest{18.7388} & \metrictablebest{1.6536} & \metrictablebest{0.3956} & 0.8914 & 0.8182 & 0.2866 & 196.2282 & 1.8394 \\
   & CFAT~\cite{ray2024cfat} & 18.1718 & 1.7708 & 0.3861 & 0.9308 & 0.7848 & 0.3208 & 215.3921 & 1.9820 \\
   & CAMixer~\cite{wang2024camixersr} & \metrictablethird{18.2404} & \metrictablethird{1.7523} & \metrictablesecond{0.3869} & 0.9129 & 0.7833 & 0.3239 & 218.8720 & 1.9625 \\
   & SRNO~\cite{wei2023super} & 18.2340 & 1.7554 & \metrictablethird{0.3862} & 0.9019 & 0.7846 & 0.3265 & 216.0787 & 2.0993 \\
   & BiDiff~\cite{chen2024binarized} & 9.6173 & 4.8091 & 0.2909 & 0.7029 & 0.5750 & 0.6146 & 300.6001 & 4.9014 \\
   & UPSR~\cite{zhang2025uncertainty} & 17.4588 & 1.9389 & 0.3594 & 0.6556 & 0.7684 & 0.3327 & 221.6730 & 2.2700 \\
   & SeD~\cite{li2024sed} & 17.3926 & 1.9531 & 0.3237 & \metrictablesecond{0.5472} & \metrictablesecond{0.8929} & \metrictablesecond{0.1926} & \metrictablesecond{131.8759} &
   \metrictablethird{1.4802} \\
   & Ours (1-step) & 17.6892 & 1.8725 & 0.3704 & 0.8203 & 0.8415 & \metrictablethird{0.2295} & \metrictablethird{153.0983} & \metrictablesecond{1.3162} \\
   & Ours & 16.5954 & 2.1184 & 0.3010 & \metrictablebest{0.5283} & \metrictablebest{0.9572} & \metrictablebest{0.1054} & \metrictablebest{69.1821} & \metrictablebest{0.1126} \\
\midrule
\multirow{12}{*}{\shortstack{
\textbf{GeoSR-Bench~\cite{li2026beyond}}\\
\textbf{VermontLC}\\
\textbf{(16$\times$)}
}}
 & Bicubic & 10.0360 & 4.7970 & 0.1583 & 0.9613 & 0.6613 & 0.4533 & 306.9003 & 2.7211 \\
   & ESRGAN~\cite{wang2019esrgan} & 17.0911 & 2.1336 & 0.2279 & \metrictablethird{0.5896} & \metrictablethird{0.8794} & 0.2823 & \metrictablethird{129.8509} & 1.9951 \\
   & ATD~\cite{zhang2024transcending} & \metrictablesecond{19.6362} & \metrictablesecond{1.6069} & 0.3357 & 0.9146 & 0.8273 & 0.2920 & 230.0503 & 2.1421 \\
   & RGT~\cite{chen2024recursive} & \metrictablebest{19.8621} & \metrictablebest{1.5638} & \metrictablebest{0.3418} & 0.8959 & 0.8120 & 0.3197 & 236.0188 & 2.2394 \\
   & CFAT~\cite{ray2024cfat} & 19.4657 & 1.6287 & \metrictablesecond{0.3366} & 0.9257 & 0.7980 & 0.3003 & 240.6607 & 2.3744 \\
   & CAMixer~\cite{wang2024camixersr} & \metrictablethird{19.5214} & \metrictablethird{1.6227} & \metrictablethird{0.3363} & 0.9220 & 0.8275 & 0.3084 & 233.4405 & 2.3926 \\
   & SRNO~\cite{wei2023super} & 19.3390 & 1.6553 & 0.3349 & 0.9135 & 0.7955 & 0.3292 & 239.7790 & 2.2382 \\
   & BiDiff~\cite{chen2024binarized} & 14.6968 & 2.9875 & 0.2852 & 0.6878 & 0.7805 & 0.4195 & 254.7816 & 2.6207 \\
   & UPSR~\cite{zhang2025uncertainty} & 18.4545 & 1.8159 & 0.3201 & 0.7185 & 0.7927 & 0.3751 & 217.6139 & 2.6571 \\
   & SeD~\cite{li2024sed} & 18.2670 & 1.8580 & 0.2683 & \metrictablesecond{0.5475} & \metrictablesecond{0.8985} & \metrictablesecond{0.2370} & \metrictablesecond{124.9241} &
   \metrictablethird{1.4385} \\
   & Ours (1-step) & 18.7090 & 1.7996 & 0.3319 & 0.8205 & 0.8186 & \metrictablethird{0.2541} & 162.1302 & \metrictablesecond{1.3965} \\
   & Ours & 18.0636 & 1.9070 & 0.2815 & \metrictablebest{0.5394} & \metrictablebest{0.9382} & \metrictablebest{0.1585} & \metrictablebest{83.5311} & \metrictablebest{0.1855} \\
\midrule
\multirow{12}{*}{\shortstack{
\textbf{GeoSR-Bench~\cite{li2026beyond}}\\
\textbf{ChesapeakeRSC}\\
\textbf{(16$\times$)}
}}
 & Bicubic & 11.0086 & 4.6604 & 0.1395 & 1.0194 & 0.6424 & 0.4843 & 303.5697 & 3.0824 \\
   & ESRGAN~\cite{wang2019esrgan} & 15.8642 & 2.6997 & 0.1413 & \metrictablebest{0.6134} & \metrictablesecond{0.8354} & \metrictablethird{0.3256} & \metrictablethird{186.3998} & 3.1011 \\
   & ATD~\cite{zhang2024transcending} & \metrictablesecond{18.4430} & \metrictablesecond{1.9725} & \metrictablesecond{0.2507} & 1.0157 & 0.7912 & 0.3463 & 239.2173 & 2.6209 \\
   & RGT~\cite{chen2024recursive} & \metrictablebest{18.6041} & \metrictablebest{1.9388} & \metrictablebest{0.2576} & 0.9835 & 0.7698 & 0.3565 & 239.4730 & \metrictablethird{2.4886} \\
   & CFAT~\cite{ray2024cfat} & \metrictablethird{18.4349} & \metrictablethird{1.9800} & 0.2491 & 1.0343 & 0.7721 & 0.3776 & 252.0155 & 3.0201 \\
   & CAMixer~\cite{wang2024camixersr} & 18.4149 & 1.9865 & \metrictablethird{0.2497} & 1.0105 & 0.7916 & 0.3606 & 249.5002 & 2.7967 \\
   & SRNO~\cite{wei2023super} & 18.3995 & 1.9819 & \metrictablethird{0.2497} & 1.0152 & 0.7354 & 0.3959 & 233.2830 & 3.0195 \\
   & BiDiff~\cite{chen2024binarized} & 12.3986 & 4.1489 & 0.1930 & 0.8163 & 0.6653 & 0.6422 & 308.0027 & 4.7852 \\
   & UPSR~\cite{zhang2025uncertainty} & 18.1033 & 2.0608 & 0.2384 & 0.8108 & 0.7350 & 0.4258 & 238.0905 & 2.9059 \\
   & SeD~\cite{li2024sed} & 17.9595 & 2.0968 & 0.2225 & \metrictablethird{0.6642} & 0.7086 & 0.3974 & 247.8346 & 3.9161 \\
   & Ours (1-step) & 17.9324 & 2.1031 & \metrictablethird{0.2497} & 0.9750 & \metrictablethird{0.8181} & \metrictablesecond{0.2918} & \metrictablesecond{185.1743} & \metrictablesecond{1.7505} \\
   & Ours & 17.2555 & 2.2705 & 0.2093 & \metrictablesecond{0.6231} & \metrictablebest{0.9435} & \metrictablebest{0.1537} & \metrictablebest{88.8785} & \metrictablebest{0.2156} \\
\midrule
\multirow{12}{*}{\shortstack{
\textbf{GeoSR-Bench~\cite{li2026beyond}}\\
\textbf{CHM-NAIP}\\
\textbf{(16$\times$)}
}}
 & Bicubic & 15.6444 & 1.6001 & 0.6636 & 1.0048 & 0.6684 & 0.5487 & 302.0875 & 3.6162 \\
   & ESRGAN~\cite{wang2019esrgan} & 15.1367 & 1.8934 & 0.6537 & 0.8794 & 0.7172 & 0.6047 & 330.1209 & 3.8099 \\
   & ATD~\cite{zhang2024transcending} & 27.5975 & 0.4621 & 0.6795 & 0.7201 & 0.6242 & 0.4299 & 270.1383 & 2.7162 \\
   & RGT~\cite{chen2024recursive} & \metrictablethird{27.6678} & \metrictablethird{0.4573} & \metrictablebest{0.6816} & 0.7242 & 0.6414 & 0.4344 & 250.5406 & 2.5823 \\
   & CFAT~\cite{ray2024cfat} & \metrictablesecond{27.8288} & \metrictablesecond{0.4523} & \metrictablesecond{0.6807} & 0.7145 & 0.6430 & 0.4536 & 266.5601 & 2.4310 \\
   & CAMixer~\cite{wang2024camixersr} & 27.3775 & 0.4730 & 0.6797 & 0.7159 & 0.6583 & 0.4394 & 287.9325 & 2.4011 \\
   & SRNO~\cite{wei2023super} & \metrictablebest{27.8359} & \metrictablebest{0.4520} & \metrictablethird{0.6803} & 0.7218 & 0.6304 & 0.4688 & 267.1674 & 3.2520 \\
   & BiDiff~\cite{chen2024binarized} & 15.8257 & 1.6505 & 0.5656 & 0.5793 & \metrictablethird{0.8534} & \metrictablethird{0.3713} & \metrictablesecond{216.3785} & \metrictablethird{1.9214} \\
   & UPSR~\cite{zhang2025uncertainty} & 23.2079 & 0.7164 & 0.6152 & \metrictablebest{0.3555} & \metrictablesecond{0.8816} & \metrictablebest{0.2095} & 240.4904 &
  \metrictablesecond{1.8644} \\
   & SeD~\cite{li2024sed} & 25.9691 & 0.5418 & 0.6369 & \metrictablesecond{0.4872} & 0.8266 & 0.3929 & 255.7569 & 2.9374 \\
   & Ours (1-step) & 21.9864 & 0.8570 & 0.6721 & 0.8070 & 0.6347 & 0.4535 & \metrictablethird{230.1802} & 3.9645 \\
   & Ours & 22.8866 & 0.7780 & 0.6030 & \metrictablethird{0.5219} & \metrictablebest{0.8830} & \metrictablesecond{0.2763} & \metrictablebest{153.8608} & \metrictablebest{0.4615} \\
\bottomrule
\end{tabular}
}
\label{tab:geosr-sr-metrics-by-task}
\vspace{-3mm}
\end{table*}

\begin{figure*}[htbp!]
    \centering
    \includegraphics[width=\linewidth]{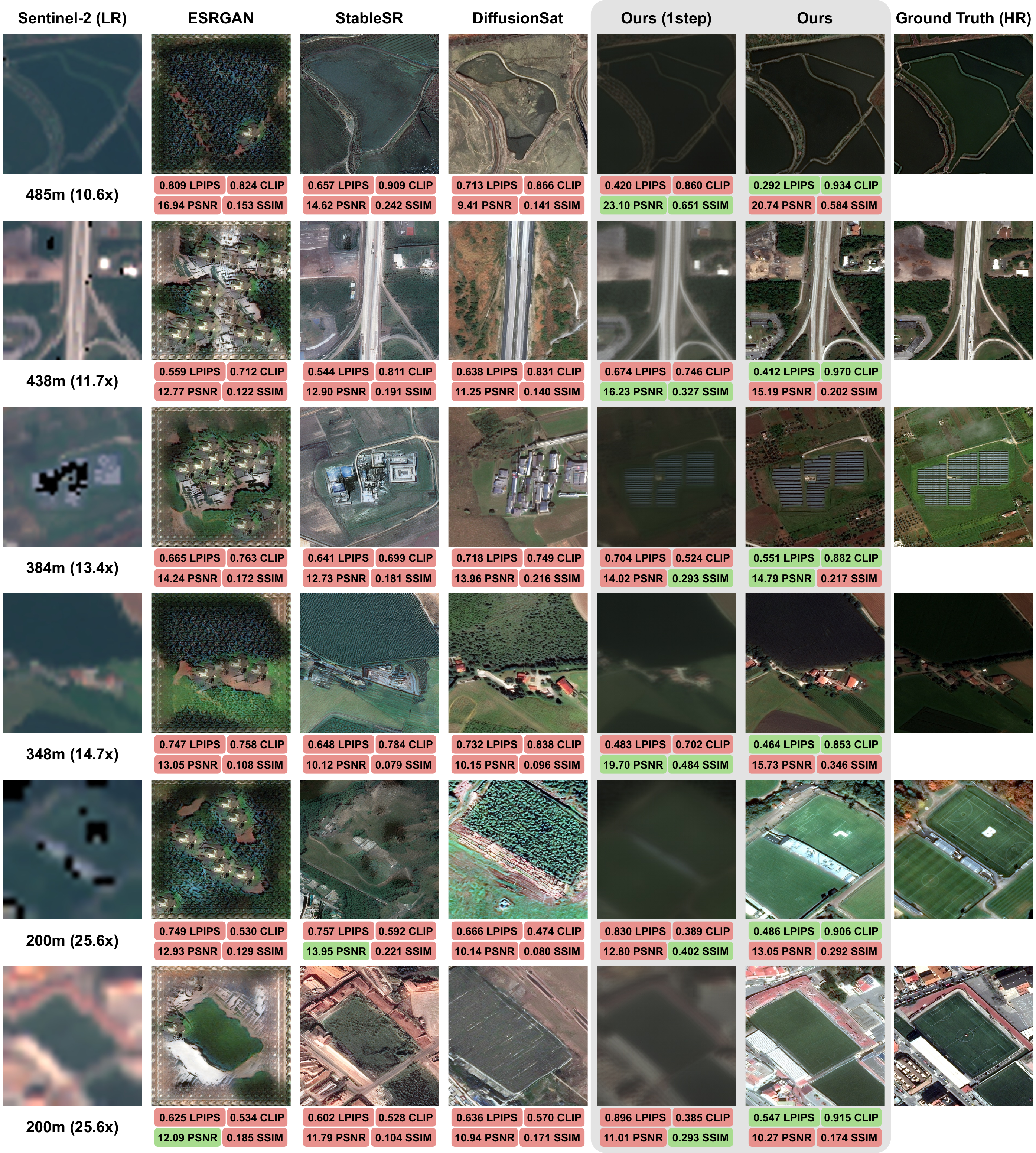}
    \caption{\textbf{Additional qualitative results on the fMoW-Sentinel dataset from $10.6\times$ to $25.6\times$ SR.} Here we show two variants of our method: \textit{Ours (1-step)} and \textit{Ours}. Our 1-step method improves pixel fidelity (PSNR/SSIM) at the cost of perceptual and semantic quality. Best viewed zoomed in to see fine details.}
    \label{fig:qualitative_comparison_appendix}
\end{figure*}

\begin{figure*}[htbp!]
    \centering
    \includegraphics[width=\linewidth]{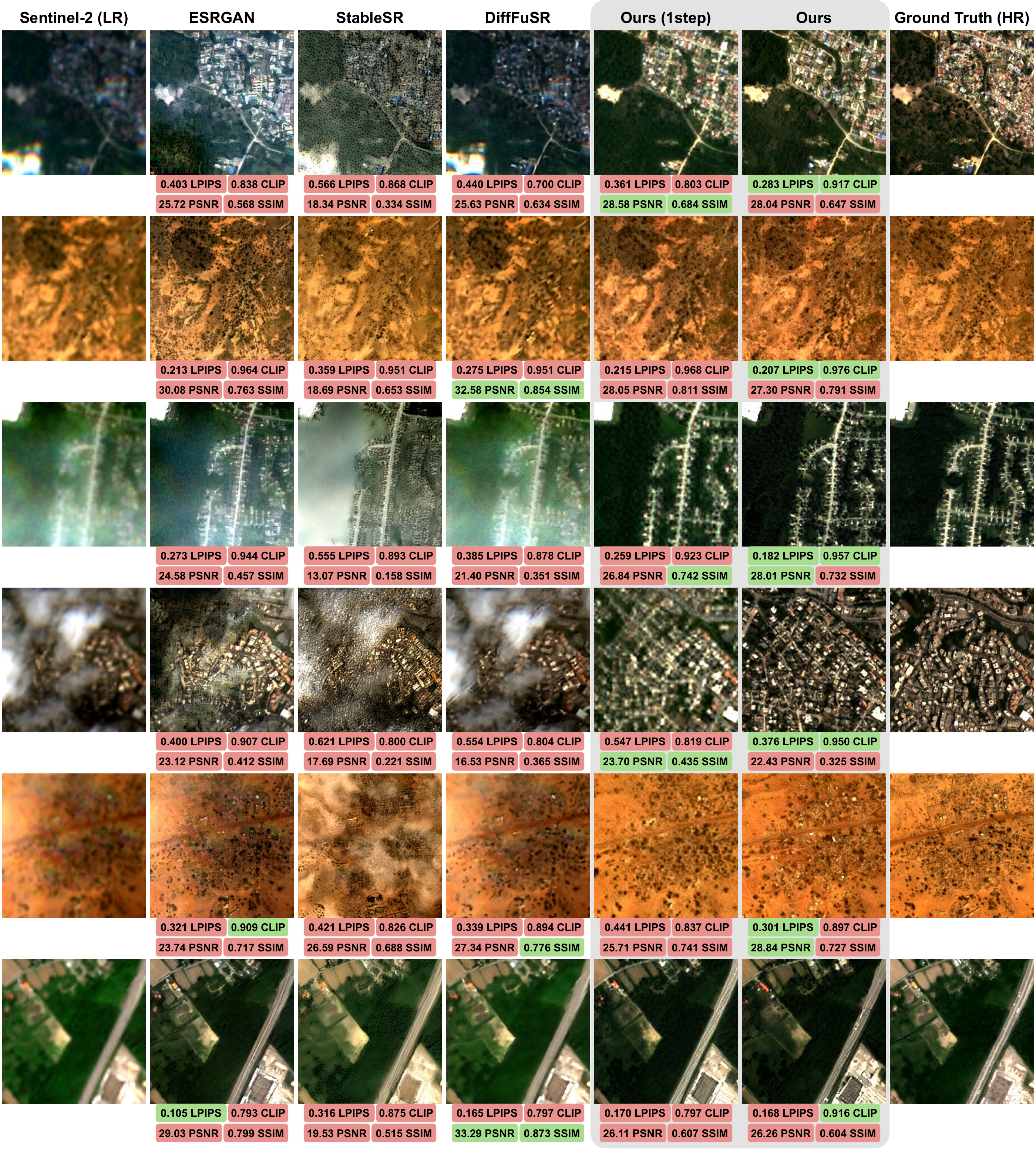}
    \caption{\textbf{Qualitative results on the WorldStrat dataset ($4\times$ SR).} 
    Our method generally yields good perceptual metrics, with the largest gains in regions where mild hallucination is required (for example, with cloud cover). Given that this dataset only performs $4\times$ SR, we find that pixel-based generative methods like ESRGAN perform well.
    Here, we also show two variants of our method: \textit{Ours (1-step)} and \textit{Ours}. Our 1-step method improves pixel fidelity (PSNR/SSIM) at the cost of perceptual and semantic quality. 
    Best viewed zoomed in to see fine details. The images have been normalized to $[0,~1]$ for visualization. 
    }
    \label{fig:worldstrat_qualitative}
\end{figure*}

\paragraph{Additional visual results.}
Figures~\ref{fig:qualitative_comparison_appendix},~\ref{fig:worldstrat_qualitative} and~\ref{fig:geosr_qualitative} show additional qualitative results from fMoW-Sentinel~\cite{christie2018functional,cong2022satmae}, WorldStrat~\cite{cornebise2022open} and GeoSR-Bench~\cite{li2026beyond} datasets respectively.

Each of the qualitative figures also shows our 1-step sampling method. These samples are drawn using a single ODE sampling step as opposed to our default of $50$ sampling steps. We explore this variant to trade perceptual quality for pixel fidelity, as measured by PSNR, ERGAS and SSIM. The flow model is trained using only a flow matching loss on the predicted velocity (\Cref{eq:fm-loss}) and no endpoint losses. This constrains the velocity field but does not promote high endpoint alignment from a single step sampling. Instead, it approximates a ``mean'' of possible solutions.

\begin{table}[htbp!]
      \centering
      \small
      \caption{Mean change in HR metrics when selecting by LR
      consistency, relative to uniform random selection from the same
      candidates. Arrows indicate the preferred direction of change;
      bold marks the best value in each column.}
      \label{tab:multiple-sampling}
      \begin{tabular}{lrrrr}
          \toprule
          LR criterion
          & $\Delta$PSNR$\uparrow$
          & $\Delta$SSIM$\uparrow$
          & $\Delta$LPIPS$\downarrow$
          & $\Delta$CLIP$\uparrow$ \\
          \midrule
          PSNR
          & $+0.221$ & $-0.0151$ & $+0.00024$ & $+0.0030$ \\
          LPIPS
          & $+0.612$ & $\mathbf{+0.0425}$ & $+0.00246$ & $-0.0049$ \\
          CLIP
          & $\mathbf{+0.626}$ & $+0.0230$
          & $\mathbf{-0.00653}$ & $\mathbf{+0.0137}$ \\
          \bottomrule
      \end{tabular}
  \end{table}

\begin{figure*}[t]
      \centering
      \includegraphics[width=0.8\textwidth]{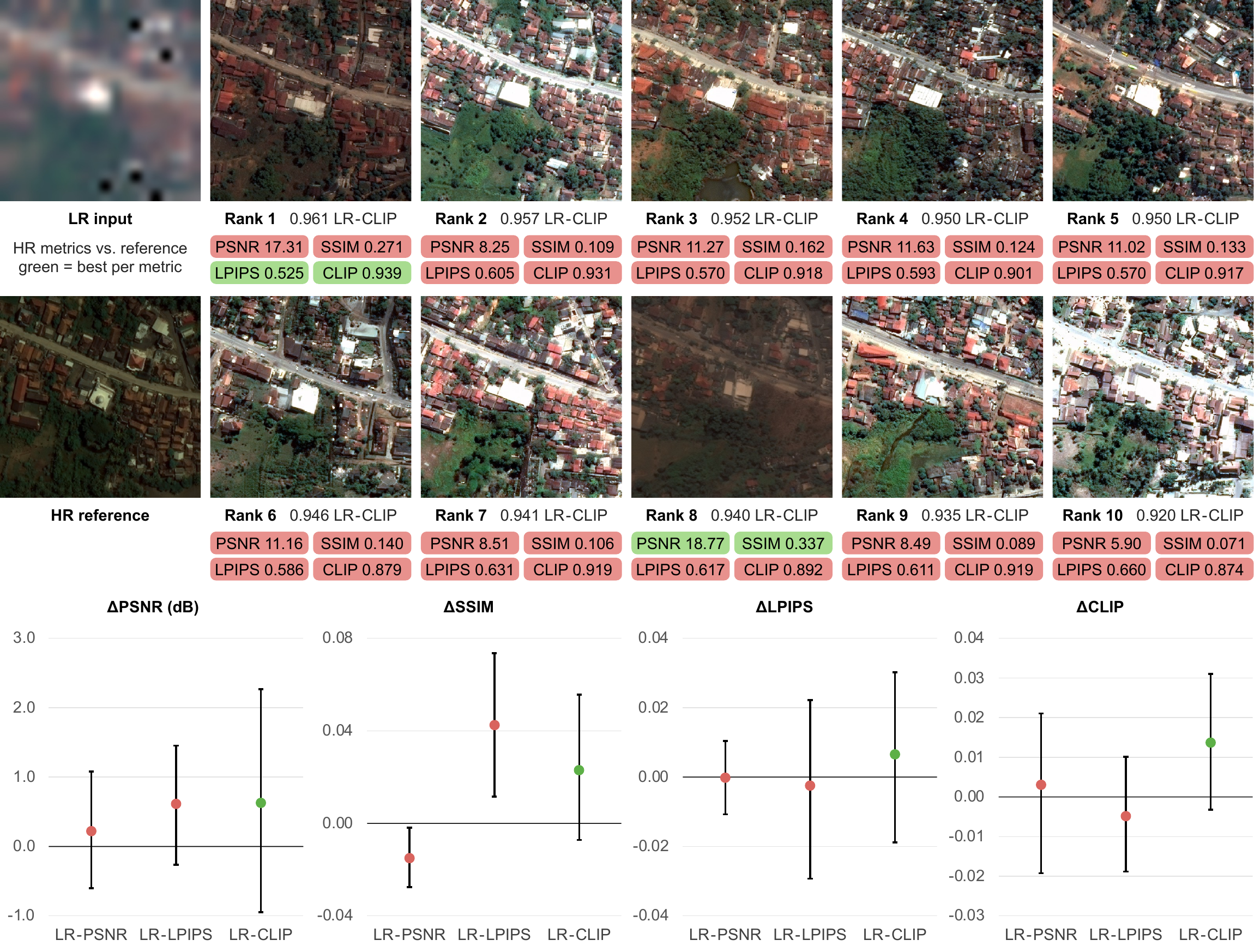}
      \caption{\textbf{Multiple SR candidates and LR-guided selection.}
      Top: ten reconstructions of the same LR observation, ordered by
      decreasing LR-CLIP consistency; the selected candidate is outlined
      in green. The HR reference is shown for comparison and is excluded
      from selection. Bottom: mean HR improvement over random selection for each LR
      criterion, with LPIPS shown as a reduction so that positive values
      indicate improvement in every panel. Error bars show 95\%
      change intervals over inputs.}
      \label{fig:multiple-sampling}
  \end{figure*}

\paragraph{Drawing multiple samples.}
\Cref{tab:multiple-sampling} illustrates sampling our SR model multiple times for the same low-resolution input. Since super-resolution is ill-posed, different noise initializations yield
alternative high-resolution reconstructions conditioned on the same observation. We investigate whether consistency with the observed LR image can guide selection among these candidates,
without access to an HR reference.

To measure LR consistency, we downsample each generated image to the native LR grid using antialiased bicubic interpolation. We then bicubically resize both the degraded generation and the LR
observation to the model's output resolution before computing PSNR, LPIPS, or CLIP similarity. HR references are used only for evaluation.

\Cref{tab:multiple-sampling} reports the mean change in HR quality
relative to uniform random selection from the same candidate set.
We compute the expected random-selection score by averaging
the HR scores of all candidates for each input. Selecting by LR-LPIPS
improves mean HR PSNR and SSIM, while selecting by LR-CLIP improves
all four evaluated mean HR metrics. We therefore use LR-CLIP as the selection criterion in this
  experiment. \Cref{fig:multiple-sampling} illustrates the candidate
  ordering and the aggregate gains from LR-guided selection.

\begin{figure*}
    \centering
    \includegraphics[page=1, width=0.75\linewidth]{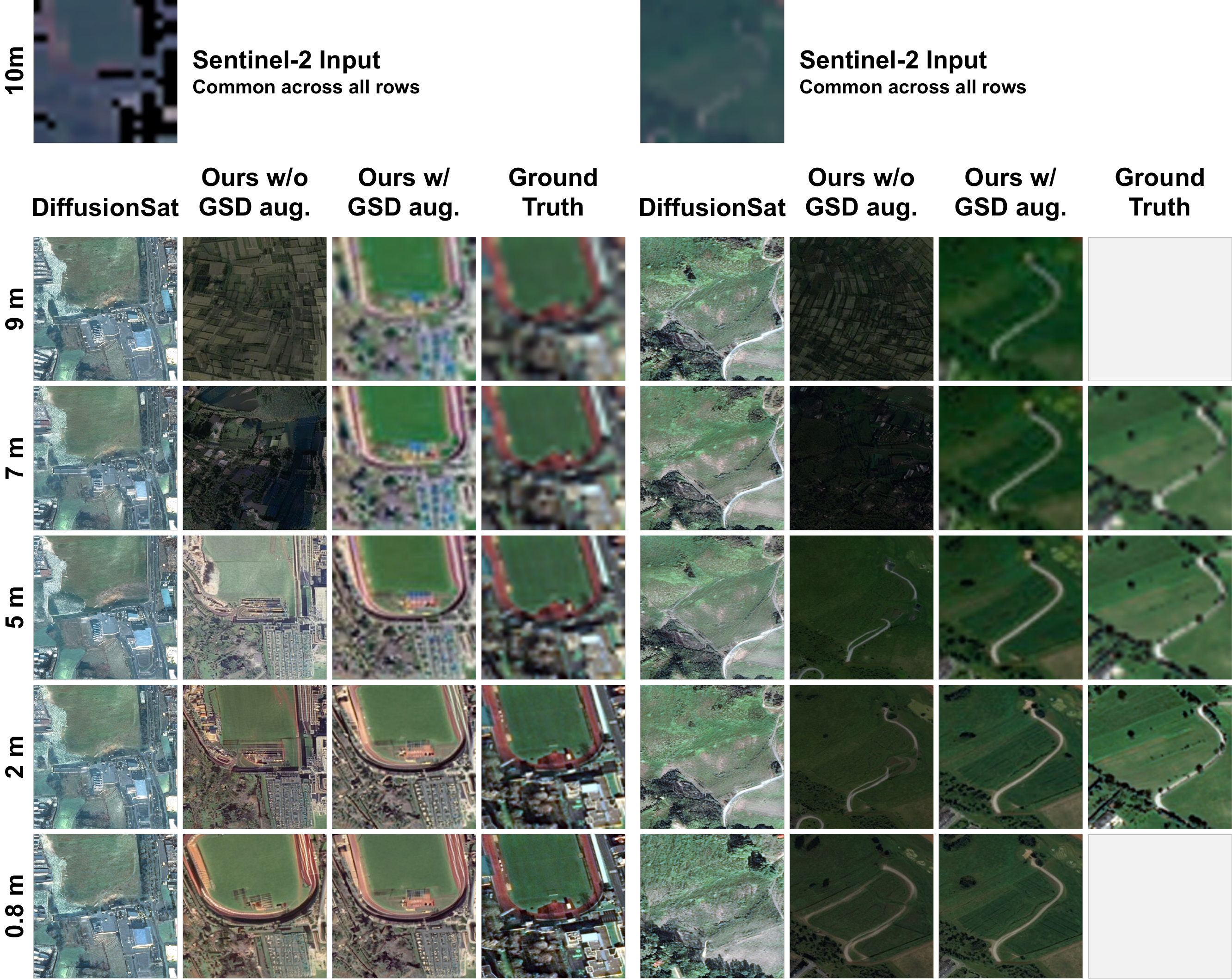}
    \vspace{-4mm}
    \begin{center}
      \rule{0.75\linewidth}{0.4pt}
    \end{center}
    \includegraphics[page=2, width=0.75\linewidth]{figures/GSD_conditioning.pdf}
    \caption{\textbf{Generation at varying Ground Sampling Distance (GSD)}. Additional qualitative samples for generation at varying target GSD from Sentinel-2 inputs at $10$\,m GSD. All results use 200 m regions at $256$\,px with the input fixed at $10$\,m/px, yielding a minimum GSD of $\approx 0.8$\,m}
    \label{fig:appendix_gsd_qualitative_1}
\end{figure*}

\paragraph{Variable GSD inputs and outputs.}
\Cref{fig:appendix_gsd_qualitative_1} shows additional qualitative samples for variable target GSD generation (\Cref{sec:gsd_conditioning}). Here we see the same trend, where our model with augmentation can generate at variable output GSD, but DiffusionSat and our model without augmentation fails.

\end{document}